\documentclass[10pt,twocolumn,letterpaper]{article}

\usepackage[pagenumbers]{cvpr}

\usepackage{cuted}

\usepackage{currfile}

\usepackage{caption}

\newcommand{\ours}{QuRe\xspace}
\usepackage{pifont}
\usepackage{algorithm}
\usepackage{algpseudocode}
\usepackage{amsthm}

\usepackage{colortbl}
\definecolor{oursbg}{RGB}{232,241,250}
\definecolor{panelbg}{gray}{0.945}

\usepackage{tikz}
\usetikzlibrary{positioning,arrows.meta,fit,calc,backgrounds,decorations.pathreplacing,shapes.geometric}

\definecolor{bpOurs}{RGB}{0,114,178}
\definecolor{bpPrior}{RGB}{213,94,0}
\definecolor{bpData}{RGB}{0,158,115}
\definecolor{bpAccent}{RGB}{230,159,0}
\definecolor{bpGray}{RGB}{110,110,110}
\definecolor{bpLight}{RGB}{238,238,238}
\colorlet{bpOursFill}{bpOurs!18}
\colorlet{bpPriorFill}{bpPrior!15}
\colorlet{bpDataFill}{bpData!15}

\tikzset{
  bp/base/.style   ={draw=black!70, line width=0.5pt, rounded corners=2pt, align=center,
                     font=\sffamily\scriptsize, minimum height=0.6cm, inner sep=3pt},
  bp/module/.style ={bp/base, fill=white},
  bp/frozen/.style ={bp/base, fill=bpLight, draw=bpGray, text=black!80},
  bp/ours/.style   ={bp/base, fill=bpOursFill, draw=bpOurs, line width=0.7pt},
  bp/prior/.style  ={bp/base, fill=bpPriorFill, draw=bpPrior},
  bp/data/.style   ={bp/base, fill=bpDataFill, draw=bpData},
  bp/todo/.style   ={bp/base, dashed, draw=bpGray, text=bpGray},
  bp/flow/.style   ={-{Latex[length=1.6mm]}, line width=0.6pt, black!75},
  bp/note/.style   ={font=\sffamily\tiny, text=bpGray, align=center},
  bp/panel/.style  ={font=\sffamily\footnotesize\bfseries, anchor=west},
  bp/frame/.style  ={draw=black!70, fill=white, line width=0.4pt},
}

\usepackage{bibunits}

\definecolor{cvprblue}{rgb}{0.21,0.49,0.74}
\usepackage[breaklinks,colorlinks,allcolors=cvprblue]{hyperref}

\title{Query-Aware Layer Pruning for On-Device Video VLMs}

\author{Anzhi Lv$^{1*}$ \quad Rongpeng Zhu$^{2*}$ \quad Weijie Zhu$^{3}$ \quad Yuzhe Zhang$^{1}$ \quad Weimin Bai$^{1}$ \quad He Sun$^{1\dagger}$\\[3pt]
{\normalsize $^{1}$Peking University \quad $^{2}$Shanghai Jiao Tong University \quad $^{3}$University of the Chinese Academy of Sciences}\\[2pt]
{\tt\small \{lvanzhi26, zhangyuzhe26, weiminbai\}@stu.pku.edu.cn \quad hesun@pku.edu.cn}\\
{\tt\small zrp1030@gmail.com \quad zhuweijie26@mails.ucas.ac.cn}
}

\usepackage{xcolor}

\begin{document}

\maketitle
{\renewcommand{\thefootnote}{\fnsymbol{footnote}}
 \footnotetext[1]{Equal contribution.}
 \footnotetext[2]{Corresponding author.}}

\begin{abstract}
Video vision-language models (VLMs) process a massive number of visual tokens per decoder layer, which hinders their deployment on resource-limited embedded devices. To address this limitation, we propose Query-Aware Recoverability (\ours), a two-stage pipeline that removes blocks of decoder layers from a video VLM while preserving its accuracy. The first stage is to score each candidate block of decoder layers by its recoverability and then remove the one with the highest score. During the second stage, we recover the pruned model via self-distillation. Recovery restores fluency but not query dependence. On different architectures, this inverts the ranking by pre-recovery damage and yields a model that ignores the query. \ours with self-distillation yields a 28-layer Qwen3-VL-4B that decodes 1.28$\times$ faster and retains 91\% of the original MMBench-Video score, and a MiniCPM-V-4.7-1B with 20\% fewer parameters that retains 93--99\% of its scores. The choice of block is decisive. On Qwen3-VL-4B, $\rho_q$ orders seven recovered blocks exactly as their MMBench-Video scores, while the loss and angular-distance criteria correlate negatively with these scores. Under identical recovery on MiniCPM-V, the block selected by \ours retains 93\% of the original score, whereas the blocks selected by similarity- and loss-based criteria retain only 81\%.
\end{abstract}

\section{Introduction}
\label{sec:intro}

\begin{figure}[t]
  \centering
  \includegraphics[width=\linewidth]{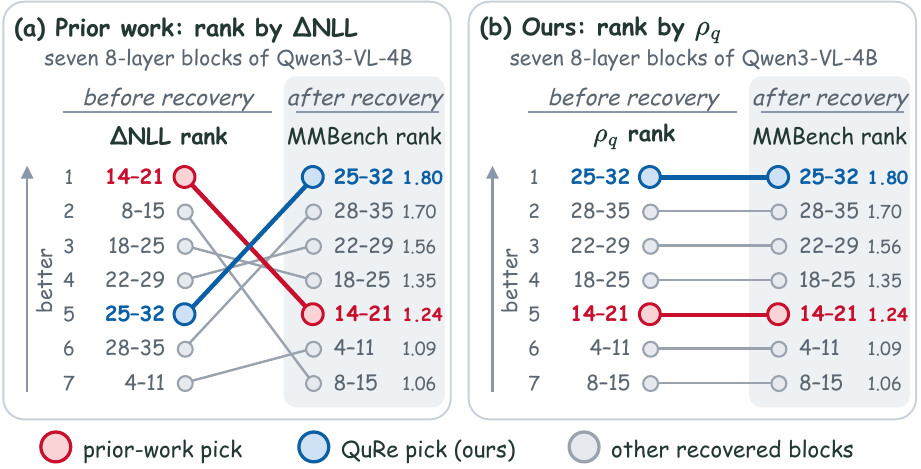}
  \caption{\textbf{Illustration of block rankings before and after recovery.} Seven 8-layer blocks ordered before training (left) and by recovered MMBench-Video score (right): (a) prior-work loss ($\Delta$NLL) misranks them, while (b) our $\rho_q$ preserves the exact order.}
  \label{fig:teaser}
\end{figure}

Video vision-language models (Video VLMs)~\cite{liu2023llava,li2025llavaonevision,qwen3vl,yao2024minicpmv} have demonstrated strong capabilities in video understanding, and post-training keeps extending them to video reasoning and grounding~\cite{zhu2026mesd,zhu2026recast,zhu2026videoted}, providing a foundation
for visual intelligence on edge devices.
Deploying these models on resource-constrained hardware, however, remains challenging: video inputs typically contain massive visual tokens, which leads to substantial computation, memory, and KV cache overhead.
This challenge motivates the development of efficient compression methods.

Existing approaches broadly follow two directions.
The first is to train lightweight models from scratch. However,
this approach requires substantial pre-training resources and may
necessitate training separate models for different hardware
budgets.
The second is to compress a pre-trained model, reusing the knowledge acquired by the original model and offering a more practical path to deployment~\cite{xia2024sheared,muralidharan2024minitron}.
Among compression techniques, visual token compression shortens the input sequence, whereas layer pruning
  directly removes decoder layers to cut parameters, KV cache, and latency.
  In practice, it first selects a block of layers to remove and then applies brief recovery training to restore
  accuracy.

Consequently, the priority is to efficiently identify the layer block whose removal yields the strongest model after recovery.
Most existing layer selection methods rely on hidden-state similarity or language modeling loss measured before recovery, prioritizing the removal of layers that cause the least immediate degradation~\cite{men2024shortgpt,gromov2024unreasonable,ma2025shortlvlm,shopkhoev2025replaceme,song2024sleb,sreenivas2024minitron}.
These criteria, however, assess a pruned model before recovery, whereas deployment performance is determined after recovery training.
We find that pre-recovery degradation does not always predict post-recovery performance: the relative ranking of candidate blocks can even reverse.
As illustrated in \cref{fig:teaser}, pre-recovery degradation poorly predicts post-recovery performance on MMBench-Video~\cite{fang2024mmbenchvideo}: the relative ranking of candidate blocks can even reverse after identical recovery training.
The challenge is therefore to estimate a candidate's post-recovery potential without independently training every candidate.

To address this challenge, we propose \textbf{Query-Aware Recoverability (\ours{})}, a criterion for estimating the recovery potential of a pruned model.
Given a fixed video and answer, \ours{} varies the input question and measures the query awareness retained by a candidate pruned model relative to the original model.
It ranks candidate blocks using only forward passes, after which the selected model is recovered through a single self-distillation run using answers generated by the original model~\cite{thangarasa2025selfdata}.
In this way, \ours{} aligns layer selection more closely with post-recovery performance while avoiding repeated recovery training during selection.

Our contributions are as follows:
\begin{itemize}
  \item We propose Query-Aware Recoverability (\ours{}), an efficient criterion that selects a contiguous block of decoder layers. Its metric $\rho_q$ can predict which block will perform best after recovery beforehand.
    \item We develop a prune-then-recover pipeline for Video VLMs. It removes the block selected by \ours{} first and then recovers the pruned model through self-distillation~\cite{thangarasa2025selfdata}, yielding a smaller effective VLM finally. The pipeline takes about one-fortieth of the compute needed to recover every candidate on Qwen3-VL-4B.
  \item Experiments show that \ours{} selects the block that recovers best on different VLM architectures, and
  that the pruned Qwen3-VL-4B matches the decoding speed and KV cache of the natively pre-trained Qwen3-VL-2B
  while retaining 98\% of the original Video-MME~\cite{fu2024videomme} score, where Qwen3-VL-2B reaches 91\%.
\end{itemize}

\section{Related Work}
\label{sec:related}

\paragraph{\textbf{LLM compression.}}
Model compression for LLMs has progressed along three lines: quantization, distillation, and pruning.
Quantization~\cite{frantar2023gptq,lin2024awq} lowers the precision of the weights and distillation~\cite{hinton2015distilling,gu2024minillm} trains a smaller student, while pruning shrinks the model itself.
Beyond language models, distillation also accelerates iterative generative and video models into fast one-step students~\cite{wang2025uniinstruct,bai2026instantvir}.
Pruning methods are distinguished by what they remove.
At the finest granularity, unstructured pruning~\cite{han2015learning,han2016deep,frantar2023sparsegpt,sun2024wanda} zeroes individual weights without changing the shape of any layer.
Coarser, structured pruning drops whole units: channels or heads in width pruning~\cite{ma2023llmpruner,ashkboos2024slicegpt}, or entire layers in depth pruning~\cite{kim2024shortened,song2024sleb}, the latter reducing parameters, latency, and the KV cache in proportion to the removed depth~\cite{sreenivas2024minitron}.
Complementary to reducing model weights or layers, recent work also cuts generation-side token overhead by adaptively compressing verbose reasoning chains with reinforcement learning~\cite{bian2026expthink}.

\paragraph{VLM compression.}
With the rapid adoption of VLMs across multimodal understanding and downstream tasks such as 3D generation~\cite{liu2023llava,li2025llavaonevision,qwen3vl,bai2026vlm3d}, compression has extended from language models to multimodal ones.
Because visual tokens make up most of the input sequence and receive little attention in the deeper layers~\cite{chen2024fastv}, most of this work prunes tokens rather than weights.
Token pruning and merging~\cite{chen2024fastv,yang2025visionzip,huang2024prunevid,tao2025dycoke,shen2025fastvid,shao2025holitom} have emerged as the state-of-the-art approach to accelerating VLMs, shortening the visual sequence that the decoder processes at every layer.
These methods are complemented by query-aware selection~\cite{luo2026quota,zhang2025qframe,tang2025aks}, which lets the query decide which frames and tokens the model reads.
All of these keep every weight, and compact VLMs such as MiniCPM-V~\cite{yao2024minicpmv} and the small members of model families~\cite{qwen3vl} exist only at their released sizes.
Depth pruning instead removes whole decoder layers from a released model: token compression acts on the sequence while layer removal acts on the depth, and the two savings compose.
For VLMs it is recent: Short-LVLM~\cite{ma2025shortlvlm} and Khaki \etal~\cite{khaki2026pruningregimes} score layers by feature similarity on vision and language tokens, and others skip or prune layers, heads, or channels~\cite{hartman2025skipit,huang2026structural,cho2026eddyvl,wu2025ukmp}.
After removal, the pruned model is recovered by a short training run, with LoRA~\cite{ma2023llmpruner,kim2024shortened}, continued pre-training~\cite{kim2024shortened,xia2024sheared}, or distillation from the original model~\cite{muralidharan2024minitron,thangarasa2025selfdata}.
Learning from a model's own responses is also the basis of recent post-training of video VLMs, where a self-teacher conditioned on privileged evidence refines the responses of the policy~\cite{zhu2026mesd,zhu2026recast,zhu2026videoted}; recovery here uses the simplest form of this idea, the fixed answers of the unpruned model as targets.

\paragraph{Depth pruning and recoverability.}
What depth pruning must decide first is which layers to remove. Most selection criteria rank the candidate layers before any recovery takes place.
For language models, pre-recovery criteria score a block on the unpruned model by the damage its removal causes, either to the hidden states, as ShortGPT~\cite{men2024shortgpt}, Gromov \etal~\cite{gromov2024unreasonable}, and LLM-Streamline~\cite{chen2025streamline}, or to the loss, as SLEB~\cite{song2024sleb} and Minitron~\cite{sreenivas2024minitron} (\cref{sec:supp-criteria}).
Recovery reorders pruned candidates: Minitron observes that the ranking of candidates changes within a few hundred retraining steps~\cite{muralidharan2024minitron}, and Feng \etal~\cite{feng2026oracle} find over tens of thousands of pruned networks that accuracy before retraining barely correlates with accuracy after it.
One response is to train the candidates, as Minitron, DarwinLM~\cite{tang2025darwinlm}, and LOOP~\cite{xu2026loop} do; the other is to estimate recoverability without training by how well a linear map restores the removed representation, as ReplaceMe~\cite{shopkhoev2025replaceme}, SPSR~\cite{yang2026spsr}, and Su \etal~\cite{su2026repair} do.
Yet a representation can look intact while the behavior it supports does not: pruned LLMs keep their perplexity while losing instruction following~\cite{jaiswal2024kick}.
Whether a model uses an input at all is established by changing that input, the test that exposed VQA models answering from language priors~\cite{goyal2017making,agrawal2018dont}.
\ours applies this test to the query: it ranks every candidate by whether the answer still depends on the query, and where query-aware methods use the query to choose what the model reads, uses it to choose which layers the model keeps.

\section{Method}
\label{sec:method}

\begin{figure*}[t]
  \centering
  \includegraphics[width=\textwidth]{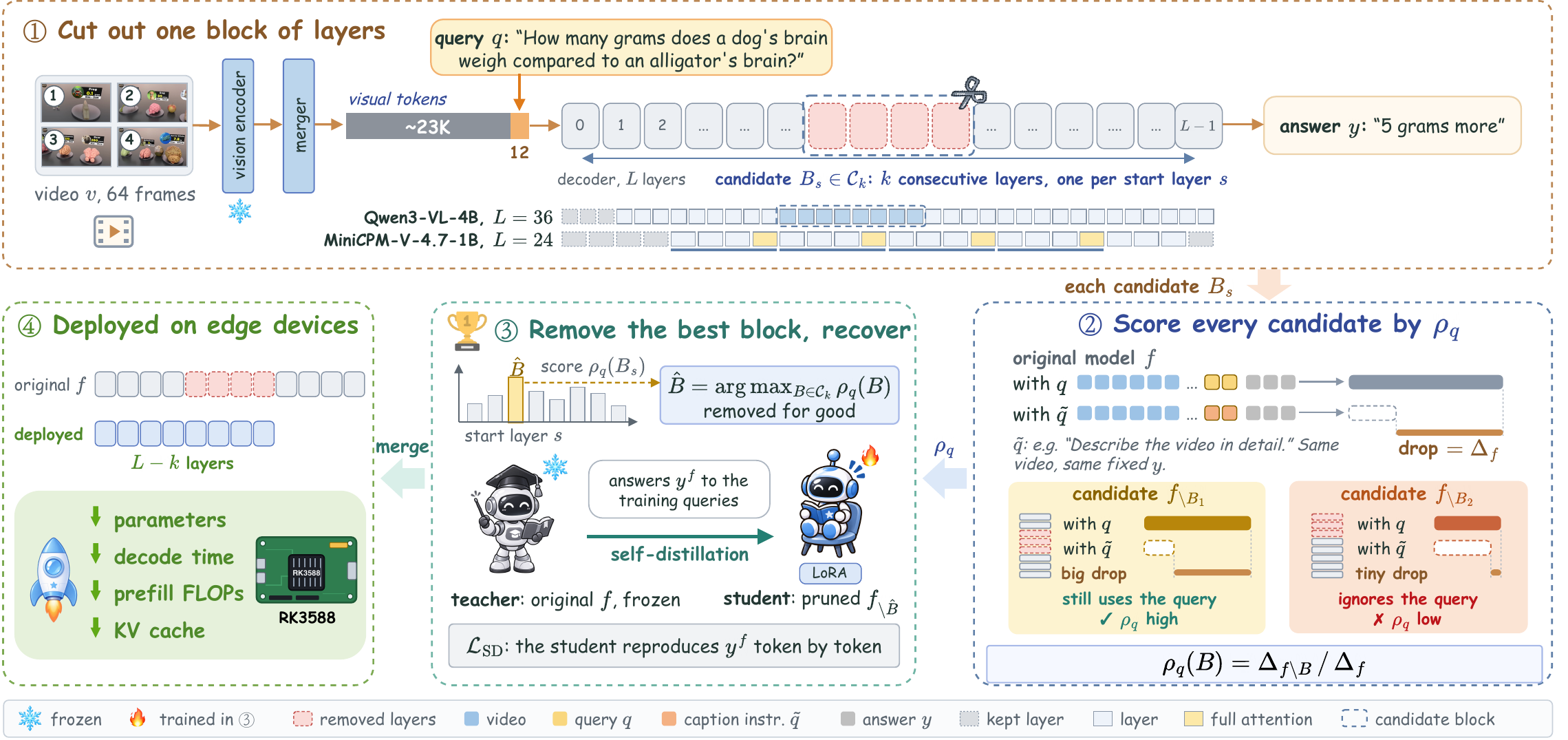}
  \caption{\textbf{\ours overview.} \textbf{(Top) Candidate blocks:} \(k\) consecutive decoder layers over valid positions in Qwen3-VL-4B and MiniCPM-V-4.7-1B. \textbf{(Bottom Right) Scoring:} replacing query \(q\) with a caption instruction \(\tilde{q}\) measures answer-likelihood drop \(\Delta\); \(\rho_q\) is the share of \(\Delta_f\) kept without \(B\). \textbf{(Bottom Center) Recovery:} the top-\(\rho_q\) block is pruned and remaining layers recover via LoRA self-distillation on original-model answers \(y^f\). \textbf{(Bottom Left) Deployment:} adapters merge into a faster \((L - k)\)-layer model.}
  \label{fig:overview}
\end{figure*}

\ours chooses which contiguous block of decoder layers to remove from a pretrained video VLM so that the model is as good as possible after recovery training.
\cref{fig:overview} shows the four steps: enumerate the candidate blocks, score each one, remove the best and recover, and deploy.
We state the problem (\cref{sec:formulation}), define the score (\cref{sec:qure}), and then select one block with it and recover the selected model by self-distillation (\cref{sec:select}).

\subsection{Problem formulation}
\label{sec:formulation}

Let $f$ be a pretrained video VLM whose language decoder has $L$ layers, indexed $0,\dots,L-1$; given a video $v$ and a query $q$, it generates an answer $y$.
We want a model with $k$ fewer decoder layers that keeps as much of the accuracy of $f$ as possible.
Available are $f$ itself, a corpus of videos with queries but without annotations, and a small probe set $\mathcal{P}$ of $N$ video question answering samples held out from the corpus; neither contains benchmark videos.
The pruned model $f_{\setminus B}$ removes one contiguous block $B = \{s,\dots,s+k-1\}$ from the candidate set $\mathcal{C}_k$ of blocks that the architecture allows (\cref{sec:arch}; step 1 of \cref{fig:overview}), renumbers the remaining layers, and keeps every other tensor unchanged; a recovery run $\mathcal{R}$ then trains it on the corpus with a fixed recipe.
With $S$ the score of a model on a benchmark, the block worth removing is
\begin{equation}
  B^\star = \operatorname*{arg\,max}_{B \in \mathcal{C}_k} \; S\big(\mathcal{R}(f_{\setminus B})\big),
  \label{eq:goal}
\end{equation}
which can be found only by recovering and evaluating every candidate.
\ours finds it from forward passes alone.

\subsection{Query awareness metric}
\label{sec:qure}

Removing a block can hurt the pruned model in two ways. On the one hand, it can break fluency: the model repeats itself or runs on until it hits the generation limit. On the other hand, it can also cut the answer's dependence on the query: the model describes the video instead of answering. Recovery training repairs the first kind of damage within a few hundred steps but not the second (\cref{sec:exp-predict}). \ours therefore scores each block on the pruned model before any recovery, by how much query dependence survives its removal (step 2 of \cref{fig:overview}).

The score is computed on the probe set $\mathcal{P} = \{(v_i, q_i, y_i)\}_{i=1}^{N}$, where $y_i$ is the answer that $f$ itself generates for $(v_i, q_i)$, and $\tilde{q}_i$ denotes a caption instruction for the same video.
For any model $g$, the length-normalized negative log-likelihood (NLL) of an answer under teacher forcing is
\begin{equation}
  \ell_g(y \mid v, q) = -\frac{1}{|y|} \sum_{t=1}^{|y|} \log p_g\big(y_t \mid y_{<t}, v, q\big),
  \label{eq:nll}
\end{equation}
and the query awareness of $g$ is the average rise of this loss when the query is replaced,
\begin{equation}
  \Delta_g = \frac{1}{N} \sum_{i=1}^{N} \Big[ \ell_g\big(y_i \mid v_i, \tilde{q}_i\big) - \ell_g\big(y_i \mid v_i, q_i\big) \Big].
  \label{eq:sens}
\end{equation}
The \ours metric of a block is the share of query awareness that its removal preserves,
\begin{equation}
  \rho_q(B) = \frac{\Delta_{f_{\setminus B}}}{\Delta_{f}} ,
  \label{eq:rhoq}
\end{equation}
which equals 1 for the original model and approaches 0 for a model whose answer no longer depends on the query.
\cref{eq:sens} isolates the dependence on the question: replacing $q_i$ by $\tilde{q}_i$ keeps the video, the answer, and every visual token fixed, so the change in $\ell$ comes only from how much the model conditions the answer on what it was asked.
Because both terms are computed on the same answer, a loss of fluency enters both and largely cancels in their difference, whereas a criterion that reads the loss or the hidden states of the untrained model adds fluency and question understanding into one number.
The ratio in \cref{eq:rhoq} expresses the sensitivity relative to the original model, which makes scores comparable across candidates and across models (\cref{sec:supp-why}).

\subsection{Block selection and recovery}
\label{sec:select}

\paragraph{Selecting a block.}
Every candidate in $\mathcal{C}_k$ is removed in memory and scored by \cref{eq:rhoq} on the same probe set, which ranks all candidates before any training.
For a budget $k$, \ours removes
\begin{equation}
  \hat{B}_{\ours} = \operatorname*{arg\,max}_{B \in \mathcal{C}_k} \rho_q(B),
  \label{eq:select}
\end{equation}
the peak of the score over the candidates (step 3 of \cref{fig:overview}).
A block with a high $\rho_q$ may cost the untrained model much of its fluency, which recovery restores, while a block with a low $\rho_q$ leaves a model that recovery trains toward describing the video (\cref{sec:exp-predict}).

\paragraph{Cost of scoring.}
The answers $y_i$ come from the original model and are shared by all candidates, so no candidate is ever decoded.
Each candidate needs two teacher-forced forward passes per probe sample.
With $N = 99$ samples, one candidate of Qwen3-VL-4B takes about 8 minutes on one A800 GPU, so scoring all 26 candidates of $\mathcal{C}_8$ takes about 3.5 GPU-hours, about 40 times less than recovering each of them with the smallest recipe in \cref{sec:exp-recovery}.
The ranking is stable well below this probe size (\cref{sec:exp-ablation}).

\paragraph{Recovering the selected model.}
We instantiate $\mathcal{R}$ with self-distillation~\cite{kim2016sequence,thangarasa2025selfdata,zhu2026mesd}, so that recovery needs no model other than $f$.
The original model answers the training queries under the evaluation protocol, and the pruned model is trained on these answers,
\begin{equation}
  \mathcal{L}_{\mathrm{SD}} = -\sum_{t=1}^{|y^{f}|} \log p_{f_{\setminus B}}\big(y^{f}_{t} \mid y^{f}_{<t}, v, q\big),
  \label{eq:sd}
\end{equation}
with the loss on answer tokens only.
These targets show the pruned model the answers its own unpruned version gives, in the format the benchmarks ask for.
Recovery trains LoRA adapters~\cite{hu2022lora} on the attention, linear-attention, and MLP projections of every remaining layer and trains the vision-to-language mergers in full, while the vision encoder and the base weights of the decoder stay frozen; the adapters are merged afterwards, which leaves a dense checkpoint of the pruned architecture.
The same objective also accepts the answers of a larger teacher in place of $y^{f}$ (\cref{sec:exp-recovery}).

\section{Experiments}
\label{sec:experiments}

We first test whether \ours selects the block that recovers best when every block receives the same recovery (\cref{sec:exp-main}), and then report the accuracy and efficiency of the final pruned models (\cref{sec:exp-final}).
Ablations cover the design of the score and the recovery recipe (\cref{sec:exp-abl}).
We close with the analysis: removing a block damages fluency and the use of the question, recovery repairs only the first, and this is why query sensitivity predicts the recovered score where pre-recovery damage does not, and signals when a depth budget leaves no recoverable block (\cref{sec:exp-predict}).

\subsection{Experimental setup}
\label{sec:setup}

\paragraph{Models and candidate blocks.}
\label{sec:arch}
We prune Qwen3-VL-4B-Instruct at $k = 8$ and MiniCPM-V-4.7-1B at $k = 4$; the two layer strips in step 1 of \cref{fig:overview} show their candidate sets.
Qwen3-VL-4B~\cite{qwen3vl} has $L = 36$ standard Transformer layers.
Its DeepStack design~\cite{meng2024deepstack} adds visual features from three vision-encoder blocks to the hidden states after decoder layers 0, 1, and 2, so we keep these layers and let $\mathcal{C}_8$ contain the 26 blocks that start at layer 3 or later.
Removing 8 layers takes the model from 4.44B to 3.63B parameters.
MiniCPM-V-4.7-1B~\cite{yao2024minicpmv} has $L = 24$ layers arranged in six periods of three Gated DeltaNet layers~\cite{yang2025gateddeltanet} followed by one full-attention layer.
Candidates are whole periods, so a removal keeps the ratio of linear to full attention, and the first period and the final layer are kept, which gives $\mathcal{C}_4$ four blocks.
The model has an untied output layer over a vocabulary of 248K tokens, which we also trim to the 138K tokens that the recovery corpus needs; the trimming involves no training and leaves the logits of the kept tokens unchanged (\cref{sec:supp-impl}).

\paragraph{Baseline.}
We compare \ours with the contiguous-block criteria that existing depth pruning uses.
Block angular distance selects the block whose input and output hidden states at the last token are closest, as in Gromov \etal~\cite{gromov2024unreasonable}, ReplaceMe~\cite{shopkhoev2025replaceme}, and self-data distillation~\cite{thangarasa2025selfdata}.
Language-model (LM) loss selects the block whose removal raises the answer NLL least, the language-modeling variant of the Minitron rule~\cite{sreenivas2024minitron}.
The deepest block removes the last $k$ allowed layers, the simple strategy that Gromov \etal and Lu \etal~\cite{lu2024reassessing} find competitive.
Per-layer criteria, which select non-contiguous layers~\cite{men2024shortgpt,ma2025shortlvlm,yang2026spsr}, are reported in \cref{sec:supp-perlayer}.

\paragraph{Recovery protocol and probe set.}
Every criterion selects on the same probe samples, removes the same number of layers, and is followed by the same recovery run: the same training samples in the same order, the same steps, adapters, learning rates, and seed.
The models of one panel of \cref{tab:main} thus differ only by the removed block.
On Qwen3-VL-4B, we recover seven of the 26 candidate blocks, spread from layer 4 to the end of the decoder, and each criterion is evaluated on the recovered block it ranks highest.
A criterion $c$ selects $\hat{B}_c = \arg\max_{B} c(B)$ without training, and since only this block is ever recovered, we judge $c$ by its regret, the gap $S(\mathcal{R}(f_{\setminus B^\star})) - S(\mathcal{R}(f_{\setminus \hat{B}_c}))$ between the best recovered block and its pick.
To judge every candidate at the upper limit of what recovery can restore, these seven blocks are distilled on the answers of the larger Qwen3-VL-32B with 16K samples and rank 64; on MiniCPM-V, all four candidates are recovered by self-distillation with the same data size and rank.
Recovery data are drawn in equal halves from the captions and the open-ended QA of LLaVA-Video-178K~\cite{zhang2024llavavideo}, with one sample per source video and every test video removed by identifier and by perceptual hashing; the original model answers each training query under the evaluation protocol.
The probe set holds 99 held-out QA samples (97 on MiniCPM-V, \cref{sec:supp-impl}), disjoint from the training and test videos, with answers generated by the original model.
\cref{sec:supp-impl} gives the full recipe.

\paragraph{Benchmarks and evaluation.}
The four benchmarks span the axis that $\rho_q$ measures, from tasks that barely depend on the query to tasks that depend on it entirely.
DREAM-1K~\cite{wang2024tarsier} asks every video for a detailed description under one fixed instruction and is scored by event-level F1.
MMBench-Video~\cite{fang2024mmbenchvideo} poses 1,998 open-ended questions over 609 videos, rated from 0 to 3 against reference answers by an LLM judge~\cite{zheng2023judging}.
Video-MME~\cite{fu2024videomme} (2,700 questions, no subtitles) and the MotionBench~\cite{hong2025motionbench} development set (4,018 questions, fine-grained motion) are multiple-choice and also require the answer format the query asks for.
Tables abbreviate the four benchmarks as DREAM, MMB, V-MME, and MotionB.
All benchmarks use 64 uniformly sampled frames, and brackets give 95\% intervals of a paired bootstrap over questions; decoding, judging, and latency measurement are detailed in \cref{sec:supp-impl,sec:supp-bench,sec:supp-prompts}.

\subsection{Block selection accuracy}
\label{sec:exp-main}

\begin{table*}[t]
  \centering
  \small
  \setlength{\tabcolsep}{3.1pt}
  \begin{tabular}{llcccccc}
    \toprule
    Criterion & Signal & Block & $\rho_q$ & MMB$\uparrow$ & DREAM$\uparrow$ & Ret.\,(\%)$\uparrow$ & Regret$\downarrow$ \\
    \midrule
    \rowcolor{panelbg} \multicolumn{8}{l}{\textit{Qwen3-VL-4B, $k = 8$ of 36 layers, 7 of 26 candidates recovered; distillation on 32B answers, 16K, rank 64}} \\
    Original model & -- & -- & 1 & 1.917 & 35.0 & 100 & -- \\
    Angular distance~\cite{gromov2024unreasonable,shopkhoev2025replaceme,thangarasa2025selfdata} & similarity & 14--21 & 0.393 & 1.243$^{c}$ & 27.5$^{c}$ & 71.7 & 0.56 \\
    LM loss~\cite{sreenivas2024minitron} & removal loss & 14--21 & 0.393 & 1.243$^{c}$ & 27.5$^{c}$ & 71.7 & 0.56 \\
    Deepest block~\cite{gromov2024unreasonable,lu2024reassessing} & depth prior & 28--35 & 0.584 & 1.700 & 33.7 & 92.5 & 0.10 \\
    \rowcolor{oursbg} \ours (ours) & recoverability & 25--32 & \textbf{0.692} & \textbf{1.801} & \textbf{34.6} & \textbf{96.4} & \textbf{0} \\
    \midrule
    \rowcolor{panelbg} \multicolumn{8}{l}{\textit{MiniCPM-V-4.7-1B, $k = 4$ of 24 layers, all 4 candidates recovered; self-distillation, 16K, rank 64}} \\
    Original model & -- & -- & 1 & 1.825 & 32.5 & 100 & -- \\
    Angular distance~\cite{gromov2024unreasonable,shopkhoev2025replaceme,thangarasa2025selfdata} & similarity & 8--11 & 0.229 & 1.474$^{a}$ & 30.6$^{a}$ & 87.4 & 0.23 \\
    LM loss~\cite{sreenivas2024minitron} & removal loss & 8--11 & 0.229 & 1.474$^{a}$ & 30.6$^{a}$ & 87.4 & 0.23 \\
    Deepest block~\cite{gromov2024unreasonable,lu2024reassessing} & depth prior & 16--19 & 0.473 & 1.703$^{b}$ & 32.2$^{b}$ & 96.3 & 0 \\
    \rowcolor{oursbg} \ours (ours) & recoverability & 16--19 & \textbf{0.473} & \textbf{1.703}$^{b}$ & \textbf{32.2}$^{b}$ & \textbf{96.3} & \textbf{0} \\
    \bottomrule
  \end{tabular}
  \caption{\textbf{\ours selects the block that recovers best.} All picks of a panel get the same recovery. Ret.: mean share of the original scores. Regret: MMBench-Video gap to the best block. Same letter, same model.}
  \label{tab:main}
\end{table*}

\paragraph{Pre-recovery criteria agree on a block, and it is the wrong one.}
On both architectures, angular distance and LM loss select the same intermediate block, and after the same recovery this block falls behind the block of \ours on every benchmark (\cref{tab:main}).
The gap on MMBench-Video is $+0.56$ on Qwen3-VL-4B, where \ours selects 25--32 over 14--21, and $+0.23$ on MiniCPM-V, where it selects 16--19 over 8--11.
The block of \ours retains 96\% of the original scores on both models, against 72\% and 87\% for the pre-recovery pick.
The two criteria fail for the same reason: they prefer the block whose removal costs the least likelihood, which is exactly the damage recovery repairs (\cref{sec:exp-predict}).
What recovery leaves unrepaired is the query sensitivity, of which 14--21 keeps 39\% and 25--32 keeps 69\% ($+0.30$).

\begin{figure}[t]
  \centering
  \includegraphics[width=\linewidth]{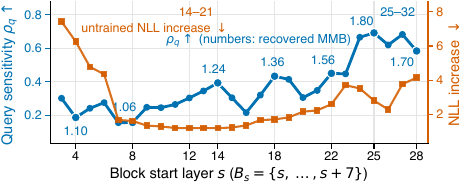}
  \caption{\textbf{Recovered scores follow $\rho_q$, not pre-recovery damage.} Over all blocks of Qwen3-VL-4B, $\rho_q$ (blue) peaks at 25--32, the NLL increase (orange) is lowest for intermediate blocks, and numbers give recovered MMBench-Video.}
  \label{fig:windows}
\end{figure}

\paragraph{$\rho_q$ ranks all candidates as recovery does.}
On the seven recovered blocks of Qwen3-VL-4B, $\rho_q$ orders the blocks exactly as their MMBench-Video scores (Spearman 1.0; \cref{fig:windows,sec:supp-sweep}), whereas LM loss and angular distance correlate negatively with the recovered score on all four benchmarks (\cref{tab:supp-sweep,fig:supp-scatter}).
Its first choice therefore has zero regret among the recovered blocks of both architectures, while the pre-recovery criteria lose 0.56 and 0.23, and on MiniCPM-V even the block with the lowest validation NLL after recovery loses 0.38 (\cref{sec:supp-depth}).
One recovery run on the first choice of $\rho_q$ thus replaces seven on Qwen3-VL-4B.

\paragraph{The selection follows $\rho_q$, not depth.}
Removing the deepest block is the strongest baseline and coincides with \ours on MiniCPM-V, but on Qwen3-VL-4B \ours ranks the deepest block 28--35 below 25--32 (0.584 against 0.692).
Recovery confirms this order: 25--32 is ahead by $+0.10$ on MMBench-Video and 0.9 F1 on DREAM-1K.
$\rho_q$ peaks before the last layers (\cref{fig:windows}), a difference between two deep blocks that a rule based on position cannot see.

\subsection{End-to-end accuracy and efficiency}
\label{sec:exp-final}

\begin{table*}[t]
  \centering
  \small
  \setlength{\tabcolsep}{1.85pt}
  \begin{tabular}{@{}lccccccccccccc@{}}
    \toprule
    & &
      & \multicolumn{4}{c}{A800 GPU}
      & \multicolumn{3}{c}{RK3588 NPU}
      & \multicolumn{4}{c}{Accuracy} \\
    \cmidrule(lr){4-7}
    \cmidrule(lr){8-10}
    \cmidrule(lr){11-14}
    Model & L & Params
      & TFLOPs & Prefill & Decode & KV
      & Prefill & Decode & Mem
      & MMB$\uparrow$ & DREAM$\uparrow$
      & V-MME$\uparrow$ & MotionB.$\uparrow$ \\
    \midrule
    Qwen3-VL-4B & 36 & 4.44B
      & 330 & 1779 & 41.9 & 3.23
      & 2653 & 190.8 & 5.52
      & 1.917 & 35.0 & 65.4 & 61.5 \\
    \rowcolor{oursbg}
    \ours & 28 & 3.63B
      & 257 & 1384 & 32.8 & 2.52
      & 1979 & 152.0 & 4.52
      & 1.746 & 33.4 & 64.2 & 61.5 \\
    Qwen3-VL-2B & 28 & 2.13B
      & 128 & 761 & 32.0 & 2.51
      & 1013 & 87.6 & 3.09
      & 1.703 & 32.0 & 59.3 & 57.0 \\
    \midrule
    MiniCPM-V-4.7-1B & 24 & 1.55B
      & 5.0 & 63 & 29.6 & 0.21
      & 808 & 45.1 & 2.21
      & 1.825 & 32.5 & 56.0 & 51.7 \\
    \rowcolor{oursbg}
    \ours & 20 & 1.25B$^{\dagger}$
      & 4.2 & 53 & 25.0 & 0.18
      & 663 & 34.4 & 1.91
      & 1.703 & 32.2 & 53.6 & 50.4 \\
    \bottomrule
  \end{tabular}
  \caption{\textbf{Removing layers speeds up prefill and decoding by 1.2--1.3\(\times\) on both a server GPU and an edge NPU.} L: decoder layers. Prefill and per-token decoding in ms. A800: KV cache in GiB, decoder prefill in TFLOPs. RK3588: 8-bit RKLLM models on the NPU, peak process memory in GiB. Qwen3-VL-2B: the natively trained 28-layer model. \(^{\dagger}\)With vocabulary trimming; layer removal alone leaves 1.47B.}
  \label{tab:final}
\end{table*}

The final models are recovered by self-distillation alone (16K samples, rank 64; \cref{tab:final}), so their scores differ from the 32B-distilled blocks of \cref{tab:main}.

\paragraph{Accuracy: pruning a larger model beats the native model of the same depth.}
Without any external teacher, the pruned Qwen3-VL-4B retains 91\% and 95\% of the original MMBench-Video and DREAM-1K scores, and the pruned MiniCPM-V retains 93--99\% on the four benchmarks.
At equal decoding speed, the pruned Qwen3-VL-4B is more accurate than the natively trained Qwen3-VL-2B, which also has 28 layers: it is ahead by 4.9 and 4.5 points on the multiple-choice benchmarks (\cref{tab:supp-cat}) and by $+1.4$ F1 on DREAM-1K, with MMBench-Video on par ($+0.04$).
The pruned model inherits the wider layers and the training of the 4B checkpoint, so it stays within 1.2 points of the original on Video-MME ($-1.2$) and MotionBench ($0.0$), with every response parsed to one option.
It reaches this from a released checkpoint and 16K training samples, without the pre-training that produced the 2B model. The 22\% of layers removed here is the range in which depth pruning without renewed pre-training operates on language models: ShortGPT and ReplaceMe remove about 25\% and retain about 90\% of the performance~\cite{men2024shortgpt,shopkhoev2025replaceme}, SLEB removes 10--20\% of the blocks~\cite{song2024sleb}, and the fraction that question answering tolerates ranges from about half for Llama-2-70B to 25\% for Phi-2 and 20\% for the Qwen family~\cite{gromov2024unreasonable}.

\paragraph{Efficiency: removed depth converts fully into speed.}
The pruned models run at the ceiling that their layer count sets: Qwen3-VL-4B without 8 of its 36 layers runs prefill 1.29$\times$ and decoding 1.28$\times$ faster, against $36/28 = 1.29\times$, and MiniCPM-V-4.7-1B without one period reaches 1.19$\times$ and 1.18$\times$, against $24/20 = 1.2\times$.
A removed layer takes its weights, its computation, and its share of the KV cache with it, so Qwen3-VL-4B keeps 82\% of its parameters and 78\% of its decoder prefill FLOPs, with a 22\% smaller KV cache, and decodes on the GPU at the speed of Qwen3-VL-2B (32.8 against 32.0\,ms per token).
On MiniCPM-V, layer removal and vocabulary trimming together leave 80\% of the parameters.
The gain carries over to an embedded board: as 8-bit models on the NPU of an RK3588, both pruned models run prefill and decoding 1.2--1.3$\times$ faster (\cref{tab:final,sec:supp-edge}).
Measurements with 8-frame video inputs on the same board are reported in \cref{tab:supp-edge}.

\subsection{Ablation studies}
\label{sec:exp-abl}

\begin{table}[t]
  \centering
  \small
  \setlength{\tabcolsep}{3.5pt}
  \begin{tabular}{llcc}
    \toprule
    Stage & Recovery & MMB $\uparrow$ & DREAM $\uparrow$ \\
    \midrule
    \rowcolor{panelbg} \multicolumn{4}{l}{\textit{Qwen3-VL-4B, block 25--32 removed}} \\
    -- & none & 0.31 & 4.7 \\
    \ding{172} & SFT on annotations & 0.98 & 31.4 \\
    \ding{173} & + KD from $f$, $\alpha{=}0.25$ & 1.33 & 32.3 \\
               & + KD from $f$, $\alpha{=}0.5$ & 1.58 & 31.9 \\
               & + KD from $f$, $\alpha{=}0.75$ & 1.69 & 32.8 \\
    \ding{173} & self-distill., 4K & 1.74 & 33.5 \\
    \ding{174} & self-distill., 16K & 1.77 & 34.0 \\
    \rowcolor{oursbg} \ding{174} & self-distill., 16K, $r{=}64$ & 1.75 & 33.4 \\
    \midrule
    \textcolor{gray}{opt.} & \textcolor{gray}{32B teacher, 16K, $r{=}64$} & \textcolor{gray}{1.80} & \textcolor{gray}{34.6} \\
    -- & original (36 layers) & 1.92 & 35.0 \\
    \midrule
    \rowcolor{panelbg} \multicolumn{4}{l}{\textit{MiniCPM-V-4.7-1B, block 16--19 removed}} \\
    \rowcolor{oursbg} \ding{174} & self-distill., 16K, $r{=}64$ & 1.70 & 32.2 \\
    -- & original (24 layers) & 1.82 & 32.5 \\
    \bottomrule
  \end{tabular}
  \caption{\textbf{Self-distillation recovers most of the original scores.} Each stage changes one element: targets (\ding{172}, \ding{173}; SFT: supervised fine-tuning; KD: knowledge distillation from the logits of the original model $f$ with weight $\alpha$), then data and rank (\ding{174}); rank 16 unless noted. Shaded: final recipe; gray: larger teacher.}
  \label{tab:recipe}
\end{table}

We ablate the two parts of \ours in turn: the score (\cref{sec:exp-ablation}) and the recovery recipe (\cref{sec:exp-recovery,tab:recipe}).
Unless noted, the ablations use Qwen3-VL-4B at $k = 8$ and report MMBench-Video after recovery.

\subsubsection{Score design}
\label{sec:exp-ablation}

\paragraph{Effect of the counterfactual query.}
The \emph{w/o counterfactual} variant drops the second forward pass and scores a block by the NLL increase of the probe answers under the original query alone, which is the LM loss criterion of \cref{tab:main}.
It selects 14--21 on Qwen3-VL-4B and 8--11 on MiniCPM-V, and after recovery these blocks fall 0.56 and 0.23 below the blocks of \ours.
The second pass is what separates the dependence on the query from the fluency that recovery restores.

\paragraph{Effect of the counterfactual choice.}
The \emph{other question} variant replaces the caption instruction with the question of another probe sample.
It ranks the seven recovered blocks in the same order (Spearman 1.0) and keeps 25--32 first, with a score of 0.73 against 0.69.
The score needs a query that the answer does not respond to, and which one it is does not matter.

\paragraph{Effect of the probe size.}
Random subsets of 30 of the 99 probe samples rank the 26 candidates with a median Spearman correlation of 0.97 to the full probe, and 50 samples leave the top block unchanged in 99.8\% of 2,000 subsets.
On MiniCPM-V, 10 samples suffice.

\subsubsection{Recovery training recipe}
\label{sec:exp-recovery}

\cref{tab:recipe} builds the recipe in three stages, each changing one element, with block 25--32 removed.

\paragraph{Effect of the recovery targets.}
Fine-tuning on the original annotations of 4K samples restores fluency and reaches 0.98 (\ding{172}).
Replacing the targets by the original model's answers to the same queries raises this to 1.74 with cross-entropy alone (\ding{173}).
Each generated answer demonstrates the response to its query in the format the benchmarks expect, whereas the annotations pull any model toward description: the same fine-tuning lowers even the unpruned model from 1.92 to 1.16 (\cref{sec:supp-grid}).

\paragraph{Effect of logit distillation.}
A logit-distillation term from the original model, with weight $\alpha$, recovers part of this gap for the annotation targets, 1.69 at the best $\alpha$, and stays below self-distillation.
Added to self-distillation, a token-level KL term gives no further gain (1.73 at the best $\alpha$; \cref{sec:supp-grid}).
The recipe therefore uses cross-entropy on generated answers alone.

\paragraph{Effect of data size, rank, and teacher.}
Self-distillation on 16K samples adds 0.03 over 4K, and rank 64 moves the score by 0.02 (\ding{174}), so we fix the largest setting of the grid, 16K samples with rank 64, for both architectures rather than select a cell on the test sets.
A stronger teacher is an option, not a requirement: answers from Qwen3-VL-32B add 0.05 at this setting (gray row), while the weaker Qwen3-VL-30B-A3B stays below self-distillation at every data size and rank (\cref{sec:supp-grid}).

\paragraph{Effect of progressive removal.}
The \emph{progressive} variant removes the block two layers at a time and recovers after each step.
It reaches 1.66 with 4K samples and 1.74 with 16K, against 1.74 and 1.77 for removing the block at once, in line with Minitron~\cite{muralidharan2024minitron}.
\ours therefore removes the selected block in one step and recovers once.

\subsection{Analysis}
\label{sec:exp-predict}

\begin{figure}[t]
  \centering
  \includegraphics[width=\linewidth]{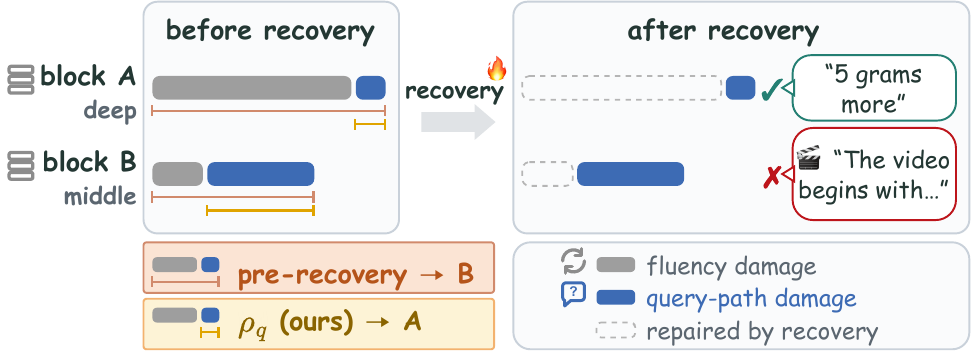}
  \caption{\textbf{Recovery repairs lost fluency (gray) but not the lost use of the question (blue).} Pre-recovery scores read the whole bar; $\rho_q$ reads only the blue part.}
  \label{fig:static}
\end{figure}

\paragraph{Removal damages fluency and query use, but long sequences and narration hide the latter.} Pruning harms an untrained model in two ways: it can break fluency (causing repetition or generation-limit runs) or sever query conditioning (making the model describe the video instead). Pre-recovery criteria conflate both into one score dominated by fluency (\cref{fig:static,tab:supp-cases}). On Qwen3-VL-4B, removing 25--32 retains only 6\% of per-token likelihood (vs. 30\% for 14--21) because 96\% of its untrained answers hit the generation limit; however, recovery repairs this decoding failure within a few hundred steps (\cref{fig:supp-curves}), whereas query sensitivity and final scores both favor 25--32 (\cref{fig:windows,tab:main}). Validation NLL misleads similarly after recovery: MiniCPM-V block 4--7 achieves the lowest validation NLL yet the worst MMBench-Video score (\cref{sec:supp-depth}). Meanwhile, query damage remains invisible to prior criteria for two reasons: first, with a median of 23K visual tokens against 12 query tokens per clip, token-averaged scores dilute the query to ~1/2000 (and last-token angles see only one position); second, a query-blind model falls back to fluent video narration---matching the caption half of the recovery corpus---and thus looks lightly damaged before training.

\begin{figure}[t]
  \centering
  \includegraphics[width=\linewidth]{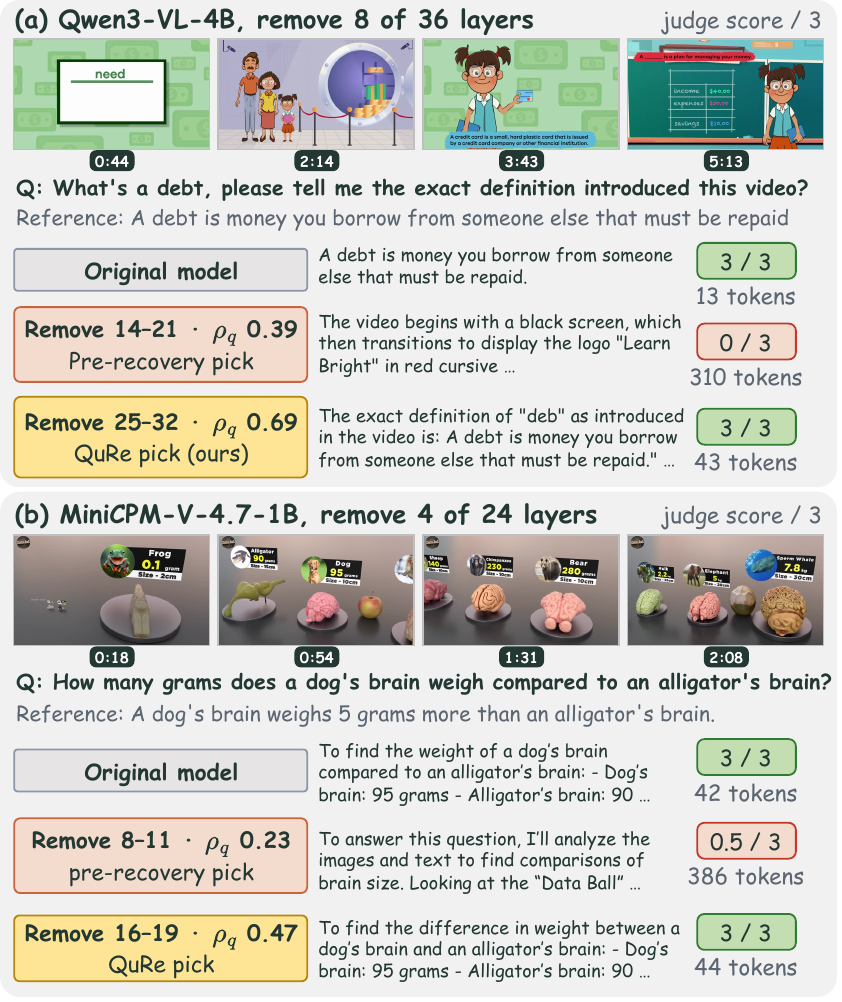}
  \caption{\textbf{The pre-recovery pick narrates the video; the \ours pick answers the query.} One MMBench-Video question each for (a) Qwen3-VL-4B and (b) MiniCPM-V-4.7-1B after the same recovery. Answers are verbatim and truncated.}
  \label{fig:cases}
\end{figure}

\paragraph{Lost query dependence persists as video narration and scales with task query dependence.} A model that stops reading the query before training still narrates the video after recovery (\cref{fig:cases,sec:supp-cases}): recovered Qwen3-VL-4B (14--21) opens 36\% of its answers with descriptions (vs. 19\% for 25--32), and recovered MiniCPM-V (8--11) produces near-duplicate answers for 7 of 2,637 same-video query pairs (vs. 2 for 16--19 and the original model). Because paired models share identical training data and this ranking persists across data mixtures (\cref{sec:supp-data}) and recipes, the removed block itself causes this unrepairable damage: 25--32 leads 14--21 under both 4K annotation SFT (0.98 vs. 0.89) and 32B distillation (1.80 vs. 1.24). Consequently, downstream accuracy drop grows with a benchmark's query dependence: relative to the original MiniCPM-V, the 8--11 model loses only 5.9\% on DREAM-1K (whose fixed instruction is satisfied by description), compared to 19.2\% on MMBench-Video and 25.0\% on Video-MME, whereas QuRe's 16--19 loses just 0.7\%, 6.7\%, and 4.2\%.

\paragraph{$\rho_q$ signals when a budget leaves no recoverable block.}
\label{sec:exp-budget}
On MiniCPM-V at $k = 8$, every candidate keeps less than 10\% of the query sensitivity, below every candidate at $k = 4$, and the recovered model of the block that block influence selects (4--11) collapses to 0.90 on MMBench-Video and 2.2\% on Video-MME.
No candidate keeps enough use of the question for recovery to build on, and $\rho_q$ shows this before any recovery run is spent.

\section{Conclusion}
\label{sec:conclusion}

\ours enables depth pruning of video VLMs by removing the block of decoder layers from which the model recovers best, instead of the block with the least pre-recovery damage.
Its metric $\rho_q$ replaces the question with a caption instruction and compares how far the answer likelihood drops in the pruned and in the original model, so each block is judged before any training by whether the answer still depends on the question.
Scoring all 26 candidates of Qwen3-VL-4B this way takes about 3.5 GPU-hours, less than a single recovery run.
The pruned model is then recovered by self-distillation, in which the original model answers 16K training queries and the pruned model is trained on these answers with a cross-entropy loss, updating LoRA adapters on every remaining decoder layer and the vision-to-language mergers, so recovery needs neither annotations nor a larger teacher.
Under identical recovery, $\rho_q$ orders seven recovered blocks of Qwen3-VL-4B exactly as their MMBench-Video scores, and the block it selects recovers best on different VLM architectures.
\ours yields a 28-layer Qwen3-VL-4B that decodes 1.28$\times$ faster and retains 91\% of the original MMBench-Video score (95\% on DREAM-1K), and a MiniCPM-V-4.7-1B with 20\% fewer parameters that retains 93\% of its MMBench-Video score, where the block of similarity and loss criteria retains 81\%.

\section*{LLM Usage Statement}

We used Claude Opus 5.5 (Anthropic) to refine the manuscript and to assist in writing and debugging scripts. The authors reviewed all AI-edited text and all AI-assisted code. In addition, GLM-5.3 served as the automatic judge that scores model responses on the open-ended benchmarks. The formulation of research questions, experimental design, data analysis, and final conclusions were exclusively driven by the human authors, who assume full responsibility for the content of this work.

{\small
\bibliographystyle{ieeenat_fullname}
\bibliography{main}

\begin{thebibliography}{25}
\providecommand{\natexlab}[1]{#1}
\providecommand{\url}[1]{\texttt{#1}}
\expandafter\ifx\csname urlstyle\endcsname\relax
  \providecommand{\doi}[1]{doi: #1}\else
  \providecommand{\doi}{doi: \begingroup \urlstyle{rm}\Url}\fi

\bibitem[Ashkboos et~al.(2024)Ashkboos, Croci, do~Nascimento, Hoefler, and
  Hensman]{ashkboos2024slicegpt}
Saleh Ashkboos, Maximilian~L. Croci, Marcelo~Gennari do Nascimento, Torsten
  Hoefler, and James Hensman.
\newblock {SliceGPT:} compress large language models by deleting rows and
  columns.
\newblock In \emph{ICLR}, 2024.

\bibitem[Chen et~al.(2025)Chen, Hu, Zhang, Wang, Li, and
  Chen]{chen2025streamline}
Xiaodong Chen, Yuxuan Hu, Jing Zhang, Yanling Wang, Cuiping Li, and Hong Chen.
\newblock Streamlining redundant layers to compress large language models.
\newblock In \emph{ICLR}, 2025.

\bibitem[Fang et~al.(2024)Fang, Mao, Duan, Zhao, Li, Lin, and
  Chen]{fang2024mmbenchvideo}
Xinyu Fang, Kangrui Mao, Haodong Duan, Xiangyu Zhao, Yining Li, Dahua Lin, and
  Kai Chen.
\newblock {MMBench-Video:} a {Long-Form} {Multi-Shot} benchmark for holistic
  video understanding.
\newblock In \emph{NeurIPS}, 2024.

\bibitem[Feng et~al.(2026)Feng, Tao, and Wang]{feng2026oracle}
Sicheng Feng, Keda Tao, and Huan Wang.
\newblock Is oracle pruning the true oracle?
\newblock \emph{Trans. Mach. Learn. Res.}, 2026.

\bibitem[Fu et~al.(2025)Fu, Dai, Luo, Li, Ren, Zhang, Wang, Zhou, Shen, Zhang,
  Chen, Li, Lin, Zhao, Li, Xu, Zheng, Chen, Shan, He, and Sun]{fu2024videomme}
Chaoyou Fu, Yuhan Dai, Yongdong Luo, Lei Li, Shuhuai Ren, Renrui Zhang, Zihan
  Wang, Chenyu Zhou, Yunhang Shen, Mengdan Zhang, Peixian Chen, Yanwei Li,
  Shaohui Lin, Sirui Zhao, Ke Li, Tong Xu, Xiawu Zheng, Enhong Chen, Caifeng
  Shan, Ran He, and Xing Sun.
\newblock {Video-MME:} the {First-Ever} comprehensive evaluation benchmark of
  {Multi-modal} {LLMs} in video analysis.
\newblock In \emph{CVPR}, 2025.

\bibitem[Gromov et~al.(2025)Gromov, Tirumala, Shapourian, Glorioso, and
  Roberts]{gromov2024unreasonable}
Andrey Gromov, Kushal Tirumala, Hassan Shapourian, Paolo Glorioso, and
  Daniel~A. Roberts.
\newblock The unreasonable ineffectiveness of the deeper layers.
\newblock In \emph{ICLR}, 2025.

\bibitem[Gu et~al.(2024)Gu, Dong, Wei, and Huang]{gu2024minillm}
Yuxian Gu, Li Dong, Furu Wei, and Minlie Huang.
\newblock {MiniLLM:} knowledge distillation of large language models.
\newblock In \emph{ICLR}, 2024.

\bibitem[Hong et~al.(2025)Hong, Cheng, Yang, Wang, Wang, Gu, Huang, Dong, and
  Tang]{hong2025motionbench}
Wenyi Hong, Yean Cheng, Zhuoyi Yang, Weihan Wang, Lefan Wang, Xiaotao Gu, Shiyu
  Huang, Yuxiao Dong, and Jie Tang.
\newblock {MotionBench:} benchmarking and improving {Fine-grained} video motion
  understanding for vision language models.
\newblock In \emph{CVPR}, 2025.

\bibitem[Khaki et~al.(2026)Khaki, Safaei, and Ginotra]{khaki2026pruningregimes}
Saeed Khaki, Nima Safaei, and Kamal Ginotra.
\newblock Understanding pruning regimes in {Vision-Language} models through
  {Domain-Aware} layer selection.
\newblock \emph{arXiv preprint arXiv:2603.20275}, 2026.

\bibitem[Lu et~al.(2026)Lu, Cheng, Fang, Wang, Wei, Xu, Xuan, and
  Zhu]{lu2024reassessing}
Yao Lu, Hao Cheng, Yujie Fang, Zeyu Wang, Jiaheng Wei, Dongwei Xu, Qi Xuan, and
  Zhaowei Zhu.
\newblock Reassessing layer pruning in {LLMs:} new insights and methods.
\newblock In \emph{ICLR}, 2026.

\bibitem[Ma et~al.(2025)Ma, Suo, Wang, and Zhang]{ma2025shortlvlm}
Ji Ma, Wei Suo, Peng Wang, and Yanning Zhang.
\newblock {Short-LVLM:} compressing and accelerating large {Vision-Language}
  models by pruning redundant layers.
\newblock In \emph{ACM MM}, 2025.

\bibitem[Men et~al.(2025)Men, Xu, Zhang, Wang, Lin, Lu, Han, and
  Chen]{men2024shortgpt}
Xin Men, Mingyu Xu, Qingyu Zhang, Bingning Wang, Hongyu Lin, Yaojie Lu, Xianpei
  Han, and Weipeng Chen.
\newblock {ShortGPT:} layers in large language models are more redundant than
  you expect.
\newblock In \emph{Findings of ACL}, 2025.

\bibitem[Muralidharan et~al.(2024)Muralidharan, Sreenivas, Joshi, Chochowski,
  Patwary, Shoeybi, Catanzaro, Kautz, and Molchanov]{muralidharan2024minitron}
Saurav Muralidharan, Sharath~Turuvekere Sreenivas, Raviraj Joshi, Marcin
  Chochowski, Mostofa Patwary, Mohammad Shoeybi, Bryan Catanzaro, Jan Kautz,
  and Pavlo Molchanov.
\newblock Compact language models via pruning and knowledge distillation.
\newblock In \emph{NeurIPS}, 2024.

\bibitem[Shao et~al.(2025)Shao, Tao, Qin, You, Sui, and Wang]{shao2025holitom}
Kele Shao, Keda Tao, Can Qin, Haoxuan You, Yang Sui, and Huan Wang.
\newblock {HoliTom:} holistic token merging for fast video large language
  models.
\newblock In \emph{NeurIPS}, 2025.

\bibitem[Shen et~al.(2025)Shen, Gong, He, Zhang, Liu, Zhao, and
  Ding]{shen2025fastvid}
Leqi Shen, Guoqiang Gong, Tao He, Yifeng Zhang, Pengzhang Liu, Sicheng Zhao,
  and Guiguang Ding.
\newblock {FastVID:} dynamic density pruning for fast video large language
  models.
\newblock In \emph{NeurIPS}, 2025.

\bibitem[Shopkhoev et~al.(2025)Shopkhoev, Ali, Zhussip, Malykh, Lefkimmiatis,
  Komodakis, and Zagoruyko]{shopkhoev2025replaceme}
Dmitriy Shopkhoev, Ammar Ali, Magauiya Zhussip, Valentin Malykh, Stamatios
  Lefkimmiatis, Nikos Komodakis, and Sergey Zagoruyko.
\newblock {ReplaceMe:} network simplification via depth pruning and transformer
  block linearization.
\newblock In \emph{NeurIPS}, 2025.

\bibitem[Song et~al.(2024)Song, Oh, Kim, Kim, Kim, and Kim]{song2024sleb}
Jiwon Song, Kyungseok Oh, Taesu Kim, Hyungjun Kim, Yulhwa Kim, and Jae-Joon
  Kim.
\newblock {SLEB:} streamlining {LLMs} through redundancy verification and
  elimination of transformer blocks.
\newblock In \emph{ICML}, 2024.

\bibitem[Sreenivas et~al.(2024)Sreenivas, Muralidharan, Joshi, Chochowski,
  Mahabaleshwarkar, Shen, Zeng, Chen, Suhara, Diao,
  et~al.]{sreenivas2024minitron}
Sharath~Turuvekere Sreenivas, Saurav Muralidharan, Raviraj Joshi, Marcin
  Chochowski, Ameya~Sunil Mahabaleshwarkar, Gerald Shen, Jiaqi Zeng, Zijia
  Chen, Yoshi Suhara, Shizhe Diao, et~al.
\newblock {LLM} pruning and distillation in practice: The {Minitron} approach.
\newblock \emph{arXiv preprint arXiv:2408.11796}, 2024.

\bibitem[Su et~al.(2026)Su, Xiang, Zhang, and Zhang]{su2026repair}
Jianchang Su, Dawei Xiang, Yifan Zhang, and Wei Zhang.
\newblock Repair changes which layers to remove: Exact optima for depth pruning
  of language models.
\newblock \emph{arXiv preprint arXiv:2610.30552}, 2026.

\bibitem[Tang et~al.(2026)Tang, Sieberling, Kurtic, Shen, and
  Alistarh]{tang2025darwinlm}
Shengkun Tang, Oliver Sieberling, Eldar Kurtic, Zhiqiang Shen, and Dan
  Alistarh.
\newblock {DarwinLM:} evolutionary structured pruning of large language models.
\newblock In \emph{COLM}, 2026.

\bibitem[Thangarasa et~al.(2025)Thangarasa, Venkatesh, Lasby, Sinnadurai, and
  Lie]{thangarasa2025selfdata}
Vithursan Thangarasa, Ganesh Venkatesh, Mike Lasby, Nish Sinnadurai, and Sean
  Lie.
\newblock {Self-Data} distillation for recovering quality in pruned large
  language models.
\newblock In \emph{MLSys}, 2025.

\bibitem[Wang et~al.(2024)Wang, Yuan, Zhang, and Sun]{wang2024tarsier}
Jiawei Wang, Liping Yuan, Yuchen Zhang, and Haomiao Sun.
\newblock Tarsier: Recipes for training and evaluating large video description
  models.
\newblock \emph{arXiv preprint arXiv:2407.00634}, 2024.

\bibitem[Xu et~al.(2026)Xu, Shen, Hou, Zhang, Lin, Yin, and Wang]{xu2026loop}
Liang Xu, Shufan Shen, Zhongni Hou, Yufei Zhang, Wei Lin, Guojun Yin, and
  Shuhui Wang.
\newblock {LOOP:} {Recovery-Aligned} iterative layer pruning via {On-Policy}
  distillation.
\newblock \emph{arXiv preprint arXiv:2610.25679}, 2026.

\bibitem[Yang et~al.(2026)Yang, Deng, Chen, Zhou, and Cheng]{yang2026spsr}
Zhiguo Yang, Changjian Deng, Qinke Chen, Zijing Zhou, and Jian Cheng.
\newblock {SPSR}: Achieving superior large language model layer pruning
  performance by super-fast recovery.
\newblock In \emph{Findings of EMNLP}, Budapest, Hungary, 2026. Association for
  Computational Linguistics.

\bibitem[Zhang et~al.(2025)Zhang, Wu, Li, Li, Ma, Liu, and
  Li]{zhang2024llavavideo}
Yuanhan Zhang, Jinming Wu, Wei Li, Bo Li, Zejun Ma, Ziwei Liu, and Chunyuan Li.
\newblock {LLaVA-Video:} video instruction tuning with synthetic data.
\newblock \emph{Trans. Mach. Learn. Res.}, 2025.

\end{thebibliography}


\begin{thebibliography}{65}
\providecommand{\natexlab}[1]{#1}
\providecommand{\url}[1]{\texttt{#1}}
\expandafter\ifx\csname urlstyle\endcsname\relax
  \providecommand{\doi}[1]{doi: #1}\else
  \providecommand{\doi}{doi: \begingroup \urlstyle{rm}\Url}\fi

\bibitem[Agrawal et~al.(2018)Agrawal, Batra, Parikh, and
  Kembhavi]{agrawal2018dont}
Aishwarya Agrawal, Dhruv Batra, Devi Parikh, and Aniruddha Kembhavi.
\newblock Don't just assume; look and answer: Overcoming priors for visual
  question answering.
\newblock In \emph{CVPR}, 2018.

\bibitem[Ashkboos et~al.(2024)Ashkboos, Croci, do~Nascimento, Hoefler, and
  Hensman]{ashkboos2024slicegpt}
Saleh Ashkboos, Maximilian~L. Croci, Marcelo~Gennari do Nascimento, Torsten
  Hoefler, and James Hensman.
\newblock {SliceGPT:} compress large language models by deleting rows and
  columns.
\newblock In \emph{ICLR}, 2024.

\bibitem[Bai et~al.(2025)Bai, Cai, Chen, Chen, Chen, Cheng, Deng, Ding, Gao,
  Ge, et~al.]{qwen3vl}
Shuai Bai, Yuxuan Cai, Ruizhe Chen, Keqin Chen, Xionghui Chen, Zesen Cheng,
  Lianghao Deng, Wei Ding, Chang Gao, Chunjiang Ge, et~al.
\newblock Qwen3-vl technical report.
\newblock \emph{arXiv preprint arXiv:2511.21631}, 2025.

\bibitem[Bai et~al.(2026{\natexlab{a}})Bai, Li, Luo, Lai, Wang, Chen, and
  Sun]{bai2026vlm3d}
Weimin Bai, Yubo Li, Weijian Luo, Zeqiang Lai, Yequan Wang, Wenzheng Chen, and
  He Sun.
\newblock Let language constrain geometry: {Vision-Language} models as semantic
  and spatial critics for {3D} generation.
\newblock In \emph{ICML}, 2026{\natexlab{a}}.

\bibitem[Bai et~al.(2026{\natexlab{b}})Bai, Xu, Ren, Hao, Sun, Chen, and
  Sun]{bai2026instantvir}
Weimin Bai, Suzhe Xu, Yiwei Ren, Jinhua Hao, Ming Sun, Wenzheng Chen, and He
  Sun.
\newblock {InstantViR:} {Real-Time} video inverse problem solver with distilled
  diffusion prior.
\newblock In \emph{CVPR}, 2026{\natexlab{b}}.

\bibitem[Bian et~al.(2026)Bian, Zhang, Jin, Luo, Cheng, Wang, Jiang, and
  Wang]{bian2026expthink}
Tingcheng Bian, Yuzhe Zhang, Jing Jin, Jinchang Luo, MingQuan Cheng, Haiwei
  Wang, Wenyuan Jiang, and Miaohui Wang.
\newblock {ExpThink:} {Experience-Guided} reinforcement learning for adaptive
  {Chain-of-Thought} compression.
\newblock \emph{arXiv preprint arXiv:2605.07501}, 2026.

\bibitem[Chen et~al.(2024)Chen, Zhao, Liu, Bai, Lin, Zhou, and
  Chang]{chen2024fastv}
Liang Chen, Haozhe Zhao, Tianyu Liu, Shuai Bai, Junyang Lin, Chang Zhou, and
  Baobao Chang.
\newblock An image is worth 1/2 tokens after layer 2: {Plug-and-Play} inference
  acceleration for large {Vision-Language} models.
\newblock In \emph{ECCV}, 2024.

\bibitem[Chen et~al.(2025)Chen, Hu, Zhang, Wang, Li, and
  Chen]{chen2025streamline}
Xiaodong Chen, Yuxuan Hu, Jing Zhang, Yanling Wang, Cuiping Li, and Hong Chen.
\newblock Streamlining redundant layers to compress large language models.
\newblock In \emph{ICLR}, 2025.

\bibitem[Cho et~al.(2026)Cho, Kim, Chu, and Park]{cho2026eddyvl}
HanYeong Cho, Changwoo Kim, Taeuk Chu, and Jimin Park.
\newblock {Eddy-VL} {1.9 B}: Structural pruning and layered distillation for
  {Edge-Deployable} multimodal embedding.
\newblock \emph{arXiv preprint arXiv:2607.16316}, 2026.

\bibitem[Fang et~al.(2024)Fang, Mao, Duan, Zhao, Li, Lin, and
  Chen]{fang2024mmbenchvideo}
Xinyu Fang, Kangrui Mao, Haodong Duan, Xiangyu Zhao, Yining Li, Dahua Lin, and
  Kai Chen.
\newblock {MMBench-Video:} a {Long-Form} {Multi-Shot} benchmark for holistic
  video understanding.
\newblock In \emph{NeurIPS}, 2024.

\bibitem[Feng et~al.(2026)Feng, Tao, and Wang]{feng2026oracle}
Sicheng Feng, Keda Tao, and Huan Wang.
\newblock Is oracle pruning the true oracle?
\newblock \emph{Trans. Mach. Learn. Res.}, 2026.

\bibitem[Frantar and Alistarh(2023)]{frantar2023sparsegpt}
Elias Frantar and Dan Alistarh.
\newblock {SparseGPT:} massive language models can be accurately pruned in
  {One-Shot}.
\newblock In \emph{ICML}, 2023.

\bibitem[Frantar et~al.(2023)Frantar, Ashkboos, Hoefler, and
  Alistarh]{frantar2023gptq}
Elias Frantar, Saleh Ashkboos, Torsten Hoefler, and Dan Alistarh.
\newblock {GPTQ:} accurate {Post-Training} quantization for generative
  {Pre-trained} transformers.
\newblock In \emph{ICLR}, 2023.

\bibitem[Fu et~al.(2025)Fu, Dai, Luo, Li, Ren, Zhang, Wang, Zhou, Shen, Zhang,
  Chen, Li, Lin, Zhao, Li, Xu, Zheng, Chen, Shan, He, and Sun]{fu2024videomme}
Chaoyou Fu, Yuhan Dai, Yongdong Luo, Lei Li, Shuhuai Ren, Renrui Zhang, Zihan
  Wang, Chenyu Zhou, Yunhang Shen, Mengdan Zhang, Peixian Chen, Yanwei Li,
  Shaohui Lin, Sirui Zhao, Ke Li, Tong Xu, Xiawu Zheng, Enhong Chen, Caifeng
  Shan, Ran He, and Xing Sun.
\newblock {Video-MME:} the {First-Ever} comprehensive evaluation benchmark of
  {Multi-modal} {LLMs} in video analysis.
\newblock In \emph{CVPR}, 2025.

\bibitem[Goyal et~al.(2017)Goyal, Khot, Summers-Stay, Batra, and
  Parikh]{goyal2017making}
Yash Goyal, Tejas Khot, Douglas Summers-Stay, Dhruv Batra, and Devi Parikh.
\newblock Making the {V} in {VQA} matter: Elevating the role of image
  understanding in visual question answering.
\newblock In \emph{CVPR}, 2017.

\bibitem[Gromov et~al.(2025)Gromov, Tirumala, Shapourian, Glorioso, and
  Roberts]{gromov2024unreasonable}
Andrey Gromov, Kushal Tirumala, Hassan Shapourian, Paolo Glorioso, and
  Daniel~A. Roberts.
\newblock The unreasonable ineffectiveness of the deeper layers.
\newblock In \emph{ICLR}, 2025.

\bibitem[Gu et~al.(2024)Gu, Dong, Wei, and Huang]{gu2024minillm}
Yuxian Gu, Li Dong, Furu Wei, and Minlie Huang.
\newblock {MiniLLM:} knowledge distillation of large language models.
\newblock In \emph{ICLR}, 2024.

\bibitem[Han et~al.(2015)Han, Pool, Tran, and Dally]{han2015learning}
Song Han, Jeff Pool, John Tran, and William~J. Dally.
\newblock Learning both weights and connections for efficient neural networks.
\newblock In \emph{NeurIPS}, 2015.

\bibitem[Han et~al.(2016)Han, Mao, and Dally]{han2016deep}
Song Han, Huizi Mao, and William~J. Dally.
\newblock Deep compression: Compressing deep neural networks with pruning,
  trained quantization and huffman coding.
\newblock In \emph{ICLR}, 2016.

\bibitem[Hartman et~al.(2026)Hartman, Jayaraman, Choraria, Bhimaraju, and
  Varshney]{hartman2025skipit}
Max Hartman, Vidhata Jayaraman, Moulik Choraria, Akhil Bhimaraju, and Lav~R.
  Varshney.
\newblock {Skip-It?} theoretical conditions for layer skipping in
  {Vision-Language} models.
\newblock In \emph{ICML}, 2026.

\bibitem[Hinton et~al.(2015)Hinton, Vinyals, and Dean]{hinton2015distilling}
Geoffrey Hinton, Oriol Vinyals, and Jeff Dean.
\newblock Distilling the knowledge in a neural network.
\newblock \emph{arXiv preprint arXiv:1503.02531}, 2015.

\bibitem[Hong et~al.(2025)Hong, Cheng, Yang, Wang, Wang, Gu, Huang, Dong, and
  Tang]{hong2025motionbench}
Wenyi Hong, Yean Cheng, Zhuoyi Yang, Weihan Wang, Lefan Wang, Xiaotao Gu, Shiyu
  Huang, Yuxiao Dong, and Jie Tang.
\newblock {MotionBench:} benchmarking and improving {Fine-grained} video motion
  understanding for vision language models.
\newblock In \emph{CVPR}, 2025.

\bibitem[Hu et~al.(2022)Hu, Shen, Wallis, Allen-Zhu, Li, Wang, Wang, and
  Chen]{hu2022lora}
Edward~J. Hu, Yelong Shen, Phillip Wallis, Zeyuan Allen-Zhu, Yuanzhi Li, Shean
  Wang, Lu Wang, and Weizhu Chen.
\newblock {LoRA}: Low-rank adaptation of large language models.
\newblock In \emph{ICLR}, 2022.

\bibitem[Huang et~al.(2025)Huang, Zhou, and Han]{huang2024prunevid}
Xiaohu Huang, Hao Zhou, and Kai Han.
\newblock {PruneVid:} visual token pruning for efficient video large language
  models.
\newblock In \emph{Findings of ACL}, 2025.

\bibitem[Huang et~al.(2026)Huang, Thede, Mancini, Xu, and
  Akata]{huang2026structural}
Yiran Huang, Lukas Thede, Massimiliano Mancini, Wenjia Xu, and Zeynep Akata.
\newblock Structural pruning of large vision language models: A comprehensive
  study on pruning dynamics, recovery, and data efficiency.
\newblock \emph{IJCV}, 2026.

\bibitem[Jaiswal et~al.(2024)Jaiswal, Gan, Du, Zhang, Wang, and
  Yang]{jaiswal2024kick}
Ajay Jaiswal, Zhe Gan, Xianzhi Du, Bowen Zhang, Zhangyang Wang, and Yinfei
  Yang.
\newblock Compressing {LLMs:} the truth is rarely pure and never simple.
\newblock In \emph{ICLR}, 2024.

\bibitem[Khaki et~al.(2026)Khaki, Safaei, and Ginotra]{khaki2026pruningregimes}
Saeed Khaki, Nima Safaei, and Kamal Ginotra.
\newblock Understanding pruning regimes in {Vision-Language} models through
  {Domain-Aware} layer selection.
\newblock \emph{arXiv preprint arXiv:2603.20275}, 2026.

\bibitem[Kim et~al.(2024)Kim, Kim, Kim, Castells, Choi, Shin, and
  Song]{kim2024shortened}
Bo-Kyeong Kim, Geonmin Kim, Tae-Ho Kim, Thibault Castells, Shinkook Choi, Junho
  Shin, and Hyoung-Kyu Song.
\newblock Shortened {LLaMA:} depth pruning for large language models with
  comparison of retraining methods.
\newblock \emph{arXiv preprint arXiv:2402.02834}, 2024.

\bibitem[Kim and Rush(2016)]{kim2016sequence}
Yoon Kim and Alexander~M. Rush.
\newblock Sequence-level knowledge distillation.
\newblock In \emph{EMNLP}, 2016.

\bibitem[Li et~al.(2025)Li, Zhang, Guo, Zhang, Li, Zhang, Zhang, Zhang, Li,
  Liu, and Li]{li2025llavaonevision}
Bo Li, Yuanhan Zhang, Dong Guo, Renrui Zhang, Feng Li, Hao Zhang, Kaichen
  Zhang, Peiyuan Zhang, Yanwei Li, Ziwei Liu, and Chunyuan Li.
\newblock {LLaVA-OneVision:} easy visual task transfer.
\newblock \emph{Trans. Mach. Learn. Res.}, 2025.

\bibitem[Lin et~al.(2024)Lin, Tang, Tang, Yang, Chen, Wang, Xiao, Dang, Gan,
  and Han]{lin2024awq}
Ji Lin, Jiaming Tang, Haotian Tang, Shang Yang, Wei-Ming Chen, Wei-Chen Wang,
  Guangxuan Xiao, Xingyu Dang, Chuang Gan, and Song Han.
\newblock {AWQ:} {Activation-aware} weight quantization for {On-Device} {LLM}
  compression and acceleration.
\newblock In \emph{MLSys}, 2024.

\bibitem[Liu et~al.(2023)Liu, Li, Wu, and Lee]{liu2023llava}
Haotian Liu, Chunyuan Li, Qingyang Wu, and Yong~Jae Lee.
\newblock Visual instruction tuning.
\newblock In \emph{NeurIPS}, 2023.

\bibitem[Lu et~al.(2026)Lu, Cheng, Fang, Wang, Wei, Xu, Xuan, and
  Zhu]{lu2024reassessing}
Yao Lu, Hao Cheng, Yujie Fang, Zeyu Wang, Jiaheng Wei, Dongwei Xu, Qi Xuan, and
  Zhaowei Zhu.
\newblock Reassessing layer pruning in {LLMs:} new insights and methods.
\newblock In \emph{ICLR}, 2026.

\bibitem[Luo et~al.(2026)Luo, Chen, Zheng, Huang, Yin, Lin, Fu, Huang, Ji, Luo,
  and Ji]{luo2026quota}
Yongdong Luo, Wang Chen, Xiawu Zheng, Weizhong Huang, Shukang Yin, Haojia Lin,
  Chaoyou Fu, Jinfa Huang, Jiayi Ji, Jiebo Luo, and Rongrong Ji.
\newblock {QuoTA:} {Query-oriented} token assignment via {CoT} query decouple
  for long video comprehension.
\newblock In \emph{AAAI}, 2026.

\bibitem[Ma et~al.(2025)Ma, Suo, Wang, and Zhang]{ma2025shortlvlm}
Ji Ma, Wei Suo, Peng Wang, and Yanning Zhang.
\newblock {Short-LVLM:} compressing and accelerating large {Vision-Language}
  models by pruning redundant layers.
\newblock In \emph{ACM MM}, 2025.

\bibitem[Ma et~al.(2023)Ma, Fang, and Wang]{ma2023llmpruner}
Xinyin Ma, Gongfan Fang, and Xinchao Wang.
\newblock {LLM-Pruner:} on the structural pruning of large language models.
\newblock In \emph{NeurIPS}, 2023.

\bibitem[Men et~al.(2025)Men, Xu, Zhang, Wang, Lin, Lu, Han, and
  Chen]{men2024shortgpt}
Xin Men, Mingyu Xu, Qingyu Zhang, Bingning Wang, Hongyu Lin, Yaojie Lu, Xianpei
  Han, and Weipeng Chen.
\newblock {ShortGPT:} layers in large language models are more redundant than
  you expect.
\newblock In \emph{Findings of ACL}, 2025.

\bibitem[Meng et~al.(2024)Meng, Yang, Tian, Dai, Wu, Gao, and
  Jiang]{meng2024deepstack}
Lingchen Meng, Jianwei Yang, Rui Tian, Xiyang Dai, Zuxuan Wu, Jianfeng Gao, and
  Yu-Gang Jiang.
\newblock {DeepStack:} deeply stacking visual tokens is surprisingly simple and
  effective for {LMMs}.
\newblock In \emph{NeurIPS}, 2024.

\bibitem[Muralidharan et~al.(2024)Muralidharan, Sreenivas, Joshi, Chochowski,
  Patwary, Shoeybi, Catanzaro, Kautz, and Molchanov]{muralidharan2024minitron}
Saurav Muralidharan, Sharath~Turuvekere Sreenivas, Raviraj Joshi, Marcin
  Chochowski, Mostofa Patwary, Mohammad Shoeybi, Bryan Catanzaro, Jan Kautz,
  and Pavlo Molchanov.
\newblock Compact language models via pruning and knowledge distillation.
\newblock In \emph{NeurIPS}, 2024.

\bibitem[Shao et~al.(2025)Shao, Tao, Qin, You, Sui, and Wang]{shao2025holitom}
Kele Shao, Keda Tao, Can Qin, Haoxuan You, Yang Sui, and Huan Wang.
\newblock {HoliTom:} holistic token merging for fast video large language
  models.
\newblock In \emph{NeurIPS}, 2025.

\bibitem[Shen et~al.(2025)Shen, Gong, He, Zhang, Liu, Zhao, and
  Ding]{shen2025fastvid}
Leqi Shen, Guoqiang Gong, Tao He, Yifeng Zhang, Pengzhang Liu, Sicheng Zhao,
  and Guiguang Ding.
\newblock {FastVID:} dynamic density pruning for fast video large language
  models.
\newblock In \emph{NeurIPS}, 2025.

\bibitem[Shopkhoev et~al.(2025)Shopkhoev, Ali, Zhussip, Malykh, Lefkimmiatis,
  Komodakis, and Zagoruyko]{shopkhoev2025replaceme}
Dmitriy Shopkhoev, Ammar Ali, Magauiya Zhussip, Valentin Malykh, Stamatios
  Lefkimmiatis, Nikos Komodakis, and Sergey Zagoruyko.
\newblock {ReplaceMe:} network simplification via depth pruning and transformer
  block linearization.
\newblock In \emph{NeurIPS}, 2025.

\bibitem[Song et~al.(2024)Song, Oh, Kim, Kim, Kim, and Kim]{song2024sleb}
Jiwon Song, Kyungseok Oh, Taesu Kim, Hyungjun Kim, Yulhwa Kim, and Jae-Joon
  Kim.
\newblock {SLEB:} streamlining {LLMs} through redundancy verification and
  elimination of transformer blocks.
\newblock In \emph{ICML}, 2024.

\bibitem[Sreenivas et~al.(2024)Sreenivas, Muralidharan, Joshi, Chochowski,
  Mahabaleshwarkar, Shen, Zeng, Chen, Suhara, Diao,
  et~al.]{sreenivas2024minitron}
Sharath~Turuvekere Sreenivas, Saurav Muralidharan, Raviraj Joshi, Marcin
  Chochowski, Ameya~Sunil Mahabaleshwarkar, Gerald Shen, Jiaqi Zeng, Zijia
  Chen, Yoshi Suhara, Shizhe Diao, et~al.
\newblock {LLM} pruning and distillation in practice: The {Minitron} approach.
\newblock \emph{arXiv preprint arXiv:2408.11796}, 2024.

\bibitem[Su et~al.(2026)Su, Xiang, Zhang, and Zhang]{su2026repair}
Jianchang Su, Dawei Xiang, Yifan Zhang, and Wei Zhang.
\newblock Repair changes which layers to remove: Exact optima for depth pruning
  of language models.
\newblock \emph{arXiv preprint arXiv:2610.30552}, 2026.

\bibitem[Sun et~al.(2024)Sun, Liu, Bair, and Kolter]{sun2024wanda}
Mingjie Sun, Zhuang Liu, Anna Bair, and J.~Zico Kolter.
\newblock A simple and effective pruning approach for large language models.
\newblock In \emph{ICLR}, 2024.

\bibitem[Tang et~al.(2026)Tang, Sieberling, Kurtic, Shen, and
  Alistarh]{tang2025darwinlm}
Shengkun Tang, Oliver Sieberling, Eldar Kurtic, Zhiqiang Shen, and Dan
  Alistarh.
\newblock {DarwinLM:} evolutionary structured pruning of large language models.
\newblock In \emph{COLM}, 2026.

\bibitem[Tang et~al.(2025)Tang, Qiu, Xie, Tian, Jiao, and Ye]{tang2025aks}
Xi Tang, Jihao Qiu, Lingxi Xie, Yunjie Tian, Jianbin Jiao, and Qixiang Ye.
\newblock Adaptive keyframe sampling for long video understanding.
\newblock In \emph{CVPR}, 2025.

\bibitem[Tao et~al.(2025)Tao, Qin, You, Sui, and Wang]{tao2025dycoke}
Keda Tao, Can Qin, Haoxuan You, Yang Sui, and Huan Wang.
\newblock {DyCoke:} dynamic compression of tokens for fast video large language
  models.
\newblock In \emph{CVPR}, 2025.

\bibitem[Thangarasa et~al.(2025)Thangarasa, Venkatesh, Lasby, Sinnadurai, and
  Lie]{thangarasa2025selfdata}
Vithursan Thangarasa, Ganesh Venkatesh, Mike Lasby, Nish Sinnadurai, and Sean
  Lie.
\newblock {Self-Data} distillation for recovering quality in pruned large
  language models.
\newblock In \emph{MLSys}, 2025.

\bibitem[Wang et~al.(2024)Wang, Yuan, Zhang, and Sun]{wang2024tarsier}
Jiawei Wang, Liping Yuan, Yuchen Zhang, and Haomiao Sun.
\newblock Tarsier: Recipes for training and evaluating large video description
  models.
\newblock \emph{arXiv preprint arXiv:2407.00634}, 2024.

\bibitem[Wang et~al.(2025)Wang, Bai, Zhang, Zhang, Luo, and
  Sun]{wang2025uniinstruct}
Yifei Wang, Weimin Bai, Colin Zhang, Debing Zhang, Weijian Luo, and He Sun.
\newblock {Uni-Instruct:} {One-step} diffusion model through unified diffusion
  divergence instruction.
\newblock In \emph{NeurIPS}, 2025.

\bibitem[Wu et~al.(2025)Wu, Chen, and Wang]{wu2025ukmp}
Zimeng Wu, Jiaxin Chen, and Yunhong Wang.
\newblock Unified knowledge maintenance pruning and progressive recovery with
  weight recalling for large vision-language models.
\newblock In \emph{AAAI}, 2025.

\bibitem[Xia et~al.(2024)Xia, Gao, Zeng, and Chen]{xia2024sheared}
Mengzhou Xia, Tianyu Gao, Zhiyuan Zeng, and Danqi Chen.
\newblock Sheared {LLaMA}: Accelerating language model pre-training via
  structured pruning.
\newblock In \emph{ICLR}, 2024.

\bibitem[Xu et~al.(2026)Xu, Shen, Hou, Zhang, Lin, Yin, and Wang]{xu2026loop}
Liang Xu, Shufan Shen, Zhongni Hou, Yufei Zhang, Wei Lin, Guojun Yin, and
  Shuhui Wang.
\newblock {LOOP:} {Recovery-Aligned} iterative layer pruning via {On-Policy}
  distillation.
\newblock \emph{arXiv preprint arXiv:2610.25679}, 2026.

\bibitem[Yang et~al.(2025{\natexlab{a}})Yang, Chen, Tian, Wang, Li, Yu, and
  Jia]{yang2025visionzip}
Senqiao Yang, Yukang Chen, Zhuotao Tian, Chengyao Wang, Jingyao Li, Bei Yu, and
  Jiaya Jia.
\newblock {VisionZip:} longer is better but not necessary in vision language
  models.
\newblock In \emph{CVPR}, 2025{\natexlab{a}}.

\bibitem[Yang et~al.(2025{\natexlab{b}})Yang, Kautz, and
  Hatamizadeh]{yang2025gateddeltanet}
Songlin Yang, Jan Kautz, and Ali Hatamizadeh.
\newblock Gated delta networks: Improving {Mamba2} with delta rule.
\newblock In \emph{ICLR}, 2025{\natexlab{b}}.

\bibitem[Yang et~al.(2026)Yang, Deng, Chen, Zhou, and Cheng]{yang2026spsr}
Zhiguo Yang, Changjian Deng, Qinke Chen, Zijing Zhou, and Jian Cheng.
\newblock {SPSR}: Achieving superior large language model layer pruning
  performance by super-fast recovery.
\newblock In \emph{Findings of EMNLP}, Budapest, Hungary, 2026. Association for
  Computational Linguistics.

\bibitem[Yao et~al.(2025)Yao, Yu, Zhang, Wang, Cui, Zhu, Cai, Li, Zhao, He,
  Chen, Zhou, Zou, Zhang, Hu, Zheng, Zhou, Cai, Han, Zeng, Li, Liu, and
  Sun]{yao2024minicpmv}
Yuan Yao, Tianyu Yu, Ao Zhang, Chongyi Wang, Junbo Cui, Hongji Zhu, Tianchi
  Cai, Haoyu Li, Weilin Zhao, Zhihui He, Qianyu Chen, Huarong Zhou, Zhensheng
  Zou, Haoye Zhang, Shengding Hu, Zhi Zheng, Jie Zhou, Jie Cai, Xu Han, Guoyang
  Zeng, Dahai Li, Zhiyuan Liu, and Maosong Sun.
\newblock Efficient {GPT-4V} level multimodal large language model for
  deployment on edge devices.
\newblock \emph{Nature Communications}, 16, 2025.

\bibitem[Zhang et~al.(2025{\natexlab{a}})Zhang, Yang, Yin, Luo, and
  Luan]{zhang2025qframe}
Shaojie Zhang, Jiahui Yang, Jianqin Yin, Zhenbo Luo, and Jian Luan.
\newblock {Q-Frame:} {Query-aware} frame selection and {Multi-Resolution}
  adaptation for {Video-LLMs}.
\newblock In \emph{ICCV}, 2025{\natexlab{a}}.

\bibitem[Zhang et~al.(2025{\natexlab{b}})Zhang, Wu, Li, Li, Ma, Liu, and
  Li]{zhang2024llavavideo}
Yuanhan Zhang, Jinming Wu, Wei Li, Bo Li, Zejun Ma, Ziwei Liu, and Chunyuan Li.
\newblock {LLaVA-Video:} video instruction tuning with synthetic data.
\newblock \emph{Trans. Mach. Learn. Res.}, 2025{\natexlab{b}}.

\bibitem[Zheng et~al.(2023)Zheng, Chiang, Sheng, Zhuang, Wu, Zhuang, Lin, Li,
  Li, Xing, Zhang, Gonzalez, and Stoica]{zheng2023judging}
Lianmin Zheng, Wei-Lin Chiang, Ying Sheng, Siyuan Zhuang, Zhanghao Wu, Yonghao
  Zhuang, Zi Lin, Zhuohan Li, Dacheng Li, Eric Xing, Hao Zhang, Joseph~E.
  Gonzalez, and Ion Stoica.
\newblock Judging {LLM-as-a-Judge} with {MT-Bench} and chatbot arena.
\newblock In \emph{NeurIPS}, 2023.

\bibitem[Zhu et~al.(2026{\natexlab{a}})Zhu, Fang, Fu, Zhang, Wei, Pan, Liu,
  Jin, Sun, Lin, Gao, Ding, Yuan, He, Sun, and Wu]{zhu2026mesd}
Weijie Zhu, Han Fang, Hanyu Fu, Yuzhe Zhang, Xin Wei, Zhaoyan Pan, Feiran Liu,
  Xunjie Jin, Hongbo Sun, Zhiyu Lin, Tianyi Gao, Tianyi Ding, Ye Yuan,
  Zhongjiang He, Hao Sun, and Zhiheng Wu.
\newblock {MeSD:} {Multi-Evidence} {Self-Distillation} for {VideoLLM}.
\newblock \emph{arXiv preprint arXiv:2610.06342}, 2026{\natexlab{a}}.

\bibitem[Zhu et~al.(2026{\natexlab{b}})Zhu, Fu, Zhang, Pan, Liu, Wei, Sun, Lin,
  Yuan, Pan, Ding, Yang, He, Fang, and Sun]{zhu2026videoted}
Weijie Zhu, Hanyu Fu, Yuzhe Zhang, Zhaoyan Pan, Feiran Liu, Xin Wei, Hongbo
  Sun, Zhiyu Lin, Ye Yuan, Yi Pan, Tianyi Ding, Junxian Yang, Haocong He, Han
  Fang, and Hao Sun.
\newblock {VideoTED:} {Tree-Guided} evidence distillation for {Open-Vocabulary}
  action recognition.
\newblock \emph{arXiv preprint arXiv:2611.40371}, 2026{\natexlab{b}}.

\bibitem[Zhu et~al.(2026{\natexlab{c}})Zhu, Zhang, Guo, Lv, Fu, Ding, Liu, Zhu,
  Wei, Lin, Sun, Yuan, Fang, and Sun]{zhu2026recast}
Weijie Zhu, Yuzhe Zhang, Siyi Guo, Anzhi Lv, Hanyu Fu, Tianyi Ding, Feiran Liu,
  Rongpeng Zhu, Xin Wei, Zhiyu Lin, Hongbo Sun, Ye Yuan, Han Fang, and Hao Sun.
\newblock {RECAST:} {Training-Based} recursive {Self-Improvement} in
  {VideoLLM}.
\newblock \emph{arXiv preprint arXiv:2611.40290}, 2026{\natexlab{c}}.

\end{thebibliography}
}

\begin{bibunit}[ieeenat_fullname]
\makeatletter
\renewcommand{\bibnumfmt}[1]{[S#1]}
\renewcommand{\citenumfont}[1]{S#1}
\def\hyper@natlinkstart#1{\hyper@linkstart{cite}{cite.supp.#1}\def\hyper@nat@current{#1}}
\def\hyper@natanchorstart#1{\Hy@raisedlink{\hyper@anchorstart{cite.supp.#1}}}
\makeatother
\clearpage
\maketitlesupplementary
\appendix

\section{Implementation details}
\label{sec:supp-impl}

\begin{algorithm}[t]
  \caption{\ours: query-aware block selection and recovery}
  \label{alg:qure}
  \begin{algorithmic}[1]
    \Require model $f$ with $L$ decoder layers; budget $k$; candidate set $\mathcal{C}_k$; probe videos and queries $\{(v_i, q_i)\}_{i=1}^{N}$; caption instruction $\tilde{q}$; recovery corpus $\mathcal{D}$ of videos and queries
    \Ensure dense model with $L - k$ decoder layers
    \State $y_i \gets f(v_i, q_i)$ for $i = 1, \dots, N$ \Comment{answers of the original model, decoded once}
    \State $\Delta_f \gets \frac{1}{N} \sum_i \big[\ell_f(y_i \mid v_i, \tilde{q}) - \ell_f(y_i \mid v_i, q_i)\big]$ \Comment{\cref{eq:sens}}
    \For{$B \in \mathcal{C}_k$}
      \State $f_{\setminus B} \gets$ remove the layers of $B$ in memory and renumber the rest
      \State $\Delta_{f_{\setminus B}} \gets \frac{1}{N} \sum_i \big[\ell_{f_{\setminus B}}(y_i \mid v_i, \tilde{q}) - \ell_{f_{\setminus B}}(y_i \mid v_i, q_i)\big]$ \Comment{two forward passes per sample}
      \State $\rho_q(B) \gets \Delta_{f_{\setminus B}} / \Delta_f$ \Comment{\cref{eq:rhoq}}
    \EndFor
    \State $\hat{B} \gets \operatorname*{arg\,max}_{B \in \mathcal{C}_k} \rho_q(B)$
    \State $y^{f} \gets f(v, q)$ for every $(v, q) \in \mathcal{D}$ \Comment{self-distillation targets}
    \State train the LoRA adapters and mergers of $f_{\setminus \hat{B}}$ on $\mathcal{L}_{\mathrm{SD}}$ over $\mathcal{D}$ \Comment{\cref{eq:sd}}
    \State merge the adapters into the base weights
    \State \Return $f_{\setminus \hat{B}}$
  \end{algorithmic}
\end{algorithm}

\cref{alg:qure} lists the whole procedure.
Lines 1--8 are the selection, which decodes nothing except the $N$ probe answers of the original model and otherwise runs two teacher-forced forward passes per candidate and probe sample; lines 9--11 are the recovery of the selected block.
The probe answers of line 1 and the recovery targets of line 9 are both generated by $f$ under the evaluation protocol, so the whole pipeline uses no annotation and no model other than $f$.

\paragraph{Probe set and score.}
The probe set holds 100 held-out videos from the recovery pool, each with a caption instruction and an open-ended query; 99 queries have a valid answer from Qwen3-VL-4B, and on MiniCPM-V-4.7-1B 97 remain after dropping one video its decoder cannot read and one truncated answer.
The answers are the original model's own responses, generated under the evaluation protocol.
For each candidate, the block is removed in memory and the model reads every QA sample twice under teacher forcing, once with its query and once with the caption instruction of the same video; $\ell$ (\cref{eq:nll}) is the mean over answer tokens, and $\rho_q$ is the ratio of the mean rises (\cref{eq:sens,eq:rhoq}).
Confidence intervals are obtained by resampling probe samples (2,000 resamples).

\begin{table}[t]
  \centering
  \footnotesize
  \setlength{\tabcolsep}{3pt}
  \resizebox{\linewidth}{!}{
  \begin{tabular}{lcc}
    \toprule
     & Qwen3-VL-4B & MiniCPM-V-4.7-1B \\
    \midrule
    \rowcolor{panelbg} \multicolumn{3}{l}{\textit{Pruning}} \\
    Decoder layers $L$ & 36 & 24 \\
    Budget $k$ / candidates $|\mathcal{C}_k|$ & 8 / 26 & 4 / 4 \\
    Selected block & 25--32 & 16--19 \\
    Parameters (B) & 4.44 $\to$ 3.63 & 1.55 $\to$ 1.25 \\
    Probe samples $N$ & 99 & 97 \\
    \midrule
    \rowcolor{panelbg} \multicolumn{3}{l}{\textit{Recovery data}} \\
    Source & \multicolumn{2}{c}{LLaVA-Video-178K, captions : QA = 1 : 1} \\
    Samples & 15,963 & 15,801 \\
    Targets & \multicolumn{2}{c}{answers of the original model} \\
    \midrule
    \rowcolor{panelbg} \multicolumn{3}{l}{\textit{Optimization}} \\
    Epochs / steps & 1 / 997 & 1 / 987 \\
    Effective batch & \multicolumn{2}{c}{16} \\
    Optimizer & \multicolumn{2}{c}{AdamW} \\
    LR, LoRA / mergers & \multicolumn{2}{c}{$10^{-4}$ / $10^{-5}$} \\
    Schedule & \multicolumn{2}{c}{3\% warmup, cosine decay} \\
    Gradient clipping & \multicolumn{2}{c}{1.0} \\
    Precision & \multicolumn{2}{c}{bfloat16, flash attention} \\
    Seed & \multicolumn{2}{c}{42} \\
    \midrule
    \rowcolor{panelbg} \multicolumn{3}{l}{\textit{Adapters}} \\
    LoRA rank $r$ / $\alpha$ / dropout & \multicolumn{2}{c}{64 / 128 / 0.05} \\
    LoRA targets & attn., MLP & attn., MLP, GDN \\
    Trained in full & 4 mergers & final merger \\
    Frozen & \multicolumn{2}{c}{vision encoder, decoder base weights} \\
    \midrule
    \rowcolor{panelbg} \multicolumn{3}{l}{\textit{Inference}} \\
    Frames & \multicolumn{2}{c}{64, uniformly sampled} \\
    Decoding & \multicolumn{2}{c}{greedy, repetition penalty 1.05} \\
    Max new tokens & \multicolumn{2}{c}{1,024} \\
    \midrule
    \rowcolor{panelbg} \multicolumn{3}{l}{\textit{Compute}} \\
    GPUs & \multicolumn{2}{c}{4 $\times$ A800 80\,GB} \\
    Recovery time, 16K & 4.9 h & 67 min \\
    Scoring one candidate & 8 min, 1 GPU & -- \\
    Peak memory per GPU, 16K & 23\,GB & 5\,GB \\
    \bottomrule
  \end{tabular}}
  \caption{\textbf{One recipe recovers different VLM architectures.} Hyperparameters of the final recovery runs of \cref{tab:final}; GDN: query-key-value, gate, and output projections of the Gated DeltaNet layers; the four mergers of Qwen3-VL are the main merger and the three DeepStack mergers.}
  \label{tab:supp-hparams}
\end{table}

\paragraph{Recovery.}
Step 1 of \cref{fig:overview} shows the candidate sets of both architectures, and \cref{tab:supp-hparams} collects the hyperparameters of the final recipe, including what is trained and what stays frozen.
Recovery data come from LLaVA-Video-178K~\cite{zhang2024llavavideo}: captions from the 0--30\,s subsets and open-ended QA from the 30--60\,s and 1--2\,min subsets in equal halves, one sample per source video, no multiple-choice data, and every video decoded at the evaluation frame count so that unreadable videos are dropped.
Test videos are removed by YouTube identifier against MMBench-Video and by perceptual hashing (16 frames per video, 64-bit dHash, Hamming distance at most 6, a candidate dropped once two frames match any test frame).
The original model answers every training query under the evaluation protocol, and for Qwen3-VL-4B we keep the questions that every teacher of \cref{sec:supp-grid} answers validly (3,991 of 4,000 at 4K; 15,963 of 16,000 at 16K), so that all teachers share the same questions.
Training runs one epoch at an effective batch of 16 (249 steps at 4K, 997 at 16K) with AdamW, learning rates of $10^{-4}$ for LoRA and $10^{-5}$ for the mergers, 3\% warmup followed by cosine decay, gradient clipping at 1.0, LoRA dropout 0.05, $\alpha / r = 2$, and seed 42; the order of samples and their assignment to steps are fixed across runs.
Qwen3-VL-4B trains its main merger and three DeepStack mergers in full and MiniCPM-V its final merger; on MiniCPM-V the LoRA targets also include the query-key-value, gate, and output projections of the Gated DeltaNet layers.
A 4K run takes 79 minutes on four A800 GPUs.

\paragraph{Vocabulary trimming (MiniCPM-V).}
The output layer of MiniCPM-V-4.7-1B is untied from its embedding, so a large share of its parameters belongs to a vocabulary of 248K tokens.
We keep every special token, the 256 byte-level base symbols, every token that the tokenizer produces on the questions and answers of the recovery corpus, and the BPE merge ancestors of these tokens, which leaves 138K tokens; no benchmark text is used.
Every text remains encodable, the kept texts are re-encoded identically, and the logits of the kept tokens are bit-identical before and after trimming.
Trimming removes 0.225B parameters and the layer removal another 0.083B, from 1.5545B to 1.2466B.

\paragraph{Evaluation.}
All benchmarks use 64 uniformly sampled frames, greedy decoding with a repetition penalty of 1.05, and at most 1,024 new tokens.
Open-ended answers are judged by GLM-5.3 twice and averaged; multiple-choice accuracy uses the final answer extracted from the response, and a response without an extractable option counts as wrong (extraction rates in \cref{sec:supp-depth}).
Differences are tested by a paired bootstrap over questions (2,000 resamples, 95\% intervals, shown in brackets) and computed from unrounded per-question means, so they can differ from the difference of two rounded table entries in the last digit.

\paragraph{Efficiency.}
Latency and memory are measured on one otherwise idle A800 80GB GPU, at 64 frames, over a fixed category-balanced set of 200 samples (100 from each open-ended benchmark), and reported as medians.
The on-device measurements are described in \cref{sec:supp-edge}.
Prefill FLOPs count the linear layers and the causal attention of the language decoder at the median sequence length (23,339 tokens for Qwen3-VL).

\paragraph{Software and compute.}
Training and evaluation run in bfloat16 on PyTorch 2.6.0 with CUDA 12.4, transformers 5.20.2, flash-attention 2.7.4, and qwen-vl-utils 0.0.14, with frames decoded by decord; the Gated DeltaNet layers of MiniCPM-V use flash-linear-attention 0.4.2 and causal-conv1d 1.5.0.
MMBench-Video, DREAM-1K, and Video-MME are run through VLMEvalKit (commit \texttt{f57c3d9}) and MotionBench through the task definition of lmms-eval 0.7.3, all through the same collection code so that frame sampling is identical; the judge is GLM-5.3 through its API with reasoning disabled.
On four A800 80\,GB GPUs, a 4K recovery run of Qwen3-VL-4B takes 79 minutes with a peak of 21\,GB per GPU, the 16K run with rank 64 takes 4.9 hours (997 steps) with a peak of 23\,GB, and the 16K run of MiniCPM-V-4.7-1B takes 67 minutes (987 steps) with a peak of 5\,GB.

\section{Benchmarks and judging}
\label{sec:supp-bench}

\paragraph{DREAM-1K.}
DREAM-1K~\cite{wang2024tarsier} holds 1,000 clips drawn in equal parts from five sources, live-action films, animated films, stock footage, long YouTube videos, and short vertical videos, each with a reference description that lists the events of the clip.
Every video receives the same fixed instruction to describe it, so the task depends on the query least of the four.
The description is scored by AutoDQ: an LLM extracts the events of the generated and of the reference description, matches them by entailment, and reports precision, recall, and their F1, which the tables give in percent.

\paragraph{MMBench-Video.}
MMBench-Video~\cite{fang2024mmbenchvideo} poses 1,998 free-form questions over 609 YouTube videos of 30 seconds to 6 minutes from 16 content categories; the questions cover 26 fine-grained abilities grouped under perception and reasoning.
Each answer is rated from 0 to 3 against the reference answer by an LLM judge, and the benchmark score is the mean rating.

\paragraph{Video-MME.}
Video-MME~\cite{fu2024videomme} contains 900 videos in three duration groups of 300, short (under 2 minutes), medium (4 to 15 minutes), and long (30 to 60 minutes), from 6 domains and 30 subcategories, with 2,700 four-way multiple-choice questions of 12 task types.
We evaluate without subtitles, so the model answers from the frames alone, and report accuracy over all questions.

\paragraph{MotionBench.}
MotionBench~\cite{hong2025motionbench} tests fine-grained motion understanding with multiple-choice questions of six categories, motion recognition, location-related motion, action order, repetition count, motion-related objects, and camera motion; we use the development split, whose 4,018 questions have public answers, and report accuracy.

\paragraph{Judging.}
The open-ended benchmarks are judged by GLM-5.3 in place of the GPT-4 judge of the original protocols, for every model alike, so the scores of this paper are comparable with each other and not with leaderboard entries judged by another model.
Each MMBench-Video response is judged twice and the two ratings are averaged.
On the original Qwen3-VL-4B the two passes give the same integer for 79\% of the questions and differ by at most one point for 99\%, with means of 1.926 and 1.908; over the seven models of \cref{tab:main}, the two pass means differ by at most 0.02, the passes agree exactly on 72--79\% of the questions and within one point on at least 96\%, and their per-question Pearson correlation lies between 0.85 and 0.91.
The multiple-choice accuracies need no judge and can be set against published numbers: under our 64-frame protocol, Qwen3-VL-4B reaches 65.4 on Video-MME and Qwen3-VL-2B 59.3, against 69.3 and 61.9 reported by their authors with denser frame sampling, and MiniCPM-V-4.7-1B reaches 51.7 on MotionBench against 54.5 reported.
Multiple-choice responses are reduced to one option letter by the extraction rule of \cref{sec:supp-prompts}; a response without an extractable option counts as wrong, and the tables report how often this happens where it matters (\cref{tab:supp-mc,tab:supp-depth}).

\section{Prompts}
\label{sec:supp-prompts}

\paragraph{Probe.}
The query $q_i$ of a probe sample is the open-ended question that LLaVA-Video-178K asks about the video, and the answer $y_i$ is the response of the original model to it under the evaluation protocol.
The caption instruction $\tilde{q}_i$ is the description prompt that the same dataset pairs with the same video in its caption annotation; the dataset draws these prompts from a set of templates, such as
\begin{quote}\small
\texttt{Describe every scene and its significance in the video.}\\
\texttt{Narrate the video's unfolding events in a descriptive manner.}\\
\texttt{Elaborate on the visual and narrative elements of the video in detail.}
\end{quote}
The \emph{other question} variant of \cref{sec:exp-ablation} replaces $\tilde{q}_i$ by the question of the probe sample $N/2$ positions away in the probe order.

\paragraph{Benchmark prompts.}
Every benchmark is run through the video interface of its evaluation kit, so the model receives the 64 frames followed by one text turn.
MMBench-Video and DREAM-1K pass their question unchanged; the fixed instruction of DREAM-1K is
\begin{quote}\small
\texttt{Describe the video in detail.}
\end{quote}
Video-MME uses the template of VLMEvalKit without subtitles,
\begin{quote}\small\ttfamily\raggedright
These are the frames of a video. Select the best answer to the following multiple-choice question based on the video. Respond with only the letter (A, B, C, or D) of the correct option.\\
Question: \{question\}\\
\{A. option\}\\
\{B. option\}\\
\{C. option\}\\
\{D. option\}\\
Answer:
\end{quote}
and MotionBench the template of lmms-eval,
\begin{quote}\small\ttfamily\raggedright
\{question\}\\
\{A. option\}\\
\{B. option\}\\
\ldots\\
Answer with only the option letter (A, B, C, D, E, or F).
\end{quote}

\paragraph{Judge prompt.}
MMBench-Video answers are rated by GLM-5.3 through its API with reasoning disabled, using the system prompt and the query template of VLMEvalKit:
\begin{quote}\small\ttfamily\raggedright
As an AI assistant, your task is to evaluate a candidate answer in comparison to a given correct answer. The question itself, the correct 'groundtruth' answer, and the candidate answer will be provided to you. Your assessment should range from 0 to 3, based solely on the semantic similarity between the groundtruth and the candidate answer, disregarding any grammatical differences. A rating of 0 suggests no similarity, implying the candidate answer is entirely incorrect. A rating of 1 suggests low similarity, meaning the candidate answer is largely incorrect. A rating of 2 suggests high similarity, meaning the candidate answer is largely correct. Lastly, a rating of 3 indicates complete similarity, which means the candidate answer is entirely correct. Your response should be a single integer from 0, 1, 2, or 3.\\[2pt]
Question: \{question\}\\
Groundtruth answer: \{answer\}\\
Candidate answer: \{prediction\}\\
Your response:
\end{quote}
A reply that is not a single integer from 0 to 3 is re-queried up to three times.
DREAM-1K descriptions are scored by the AutoDQ procedure of Tarsier~\cite{wang2024tarsier} as implemented in VLMEvalKit, with the same judge: one prompt extracts at most ten atomic events from a description (``an event must include an action, motion or movement, not static information''; ``every event is represented by a brief sentence within 10 words''; ``scene cuts and camera motions are not events''), and a second prompt classifies the relation between the generated description and each reference event as entailment, neutral, or contradiction, and between the reference description and each generated event.
Recall is the share of reference events entailed by the generated description, precision the share of generated events entailed by the reference, and the tables report their F1.

\paragraph{Option extraction.}
A multiple-choice response is reduced to the option it settles on: the last explicit statement of the form ``the answer is X'', ``Answer: X'', or ``the correct option is (X)''; otherwise a letter that opens the response as an option label (``B'', ``B.'', ``(B)'', but not the article in ``A man \ldots''); otherwise the last line if it starts with an option label.
A response in which none of these is found counts as wrong.
For responses that consist of the letter alone, which are all responses of the Qwen3-VL models after recovery (\cref{tab:supp-mc}), this rule returns the same letter as the extractors shipped with the benchmarks; we use it because MiniCPM-V reasons before answering even when asked for the letter only, and the shipped extractors then pick an unrelated letter from the reasoning.

\section{What $\rho_q$ measures}
\label{sec:supp-why}

This section states, in the notation of \cref{sec:qure}, why the difference in \cref{eq:sens} removes the fluency damage that the loss criteria read and why its ratio is comparable across candidates.
It is a decomposition of the quantities we compute, not an additional assumption.

\paragraph{The common damage cancels.}
Fix a probe sample $(v_i, q_i, y_i)$ and a pruned model $g = f_{\setminus B}$.
Write the loss of $g$ under any query $q$ as the loss of $f$ plus the damage of the removal,
\begin{equation}
  \ell_g(y_i \mid v_i, q) = \ell_f(y_i \mid v_i, q) + \varepsilon_i(q),
  \label{eq:supp-damage}
\end{equation}
and split the damage into the part that both queries share and the part that depends on the query,
\begin{equation}
  \varepsilon_i(q) = a_i + b_i(q), \qquad a_i = \tfrac{1}{2}\big[\varepsilon_i(q_i) + \varepsilon_i(\tilde{q}_i)\big].
  \label{eq:supp-split}
\end{equation}
Substituting \cref{eq:supp-damage,eq:supp-split} into \cref{eq:sens} gives
\begin{equation}
  \Delta_g = \Delta_f + \frac{1}{N} \sum_{i=1}^{N} \big[b_i(\tilde{q}_i) - b_i(q_i)\big],
  \label{eq:supp-delta}
\end{equation}
\begin{equation}
  \rho_q(B) = 1 + \frac{1}{N \Delta_f} \sum_{i=1}^{N} \big[b_i(\tilde{q}_i) - b_i(q_i)\big].
  \label{eq:supp-rho}
\end{equation}
The shared damage $a_i$, which contains every loss of fluency that the removal causes regardless of what the model is asked, does not appear.
A criterion that reads $\ell_g(y_i \mid v_i, q_i)$ itself, or the increase $\varepsilon_i(q_i)$, sums $a_i$ and $b_i(q_i)$ into one number, and \cref{tab:supp-windows} shows that on long video inputs $a_i$ dominates it.

\paragraph{Two reference points.}
If removing $B$ leaves the model's use of the query intact, $b_i(q) = 0$ for both queries and $\rho_q(B) = 1$.
If the pruned model no longer conditions its answer on the query, $\ell_g(y_i \mid v_i, q_i) = \ell_g(y_i \mid v_i, \tilde{q}_i)$ for every $i$, so $\Delta_g = 0$ and $\rho_q(B) = 0$.
Between these points, $\rho_q$ is the share of the original model's query awareness that survives the removal; a block with $\rho_q$ above 1 would make the pruned model more query-dependent than the original, which no candidate block of Qwen3-VL-4B or MiniCPM-V-4.7-1B does.

\paragraph{Why the caption instruction.}
The counterfactual $\tilde{q}_i$ has to be a query under which the answer $y_i$ is still a plausible response to the video, otherwise the loss rises for both models for reasons unrelated to the query, and the rise enters $\Delta_f$ and $\Delta_g$ alike and inflates the denominator.
A caption instruction satisfies this: a description of the video is a valid output for every video, and the answers of a query-blind model drift toward exactly this description (\cref{sec:exp-predict}).
Replacing the caption instruction by the question of another probe sample, which is not a valid instruction for the video, is the \emph{other question} variant of \cref{sec:exp-ablation}.

\paragraph{The ratio is a within-budget score.}
Dividing by $\Delta_f$ removes the scale of the loss, which differs between architectures and between answer lengths, so $\rho_q$ of a block of Qwen3-VL-4B and of a block of MiniCPM-V live on the same scale.
It compares blocks that remove the same number of layers; across budgets it is not monotone in the recovered score (\cref{tab:supp-budget}), because the recoverable accuracy at a larger budget is lower even when the best block of that budget keeps a larger share of the query awareness.

\section{Depth-pruning criteria in detail}
\label{sec:supp-criteria}

This section expands the two paragraphs of \cref{sec:related} on block selection and lists what every criterion compared in this paper reads, so that the regret in \cref{tab:main} can be traced to the signal.
All criteria are label-free and run on the unpruned or the untrained pruned model; they differ in which of the two models they read and in what quantity of it.

\paragraph{Hidden-state similarity on the unpruned model.}
ShortGPT~\cite{men2024shortgpt} scores a layer by Block Influence, one minus the cosine similarity between its input and output hidden states averaged over tokens, and removes the layers with the lowest influence wherever they are.
Gromov \etal~\cite{gromov2024unreasonable} score a contiguous block by the angular distance between the hidden state entering the block and the one leaving it, at the last token, and ReplaceMe~\cite{shopkhoev2025replaceme} and self-data distillation~\cite{thangarasa2025selfdata} use the same block distance to choose where to prune.
LLM-Streamline~\cite{chen2025streamline} ranks layers by cosine similarity as well and replaces the removed ones by a small trained network.
These criteria read the unpruned model only; a block whose layers change the hidden state little is assumed to be dispensable.
On video inputs, the hidden state at the last token sits behind tens of thousands of visual tokens, and \cref{tab:supp-windows} shows that the angular distance and the summed influence both pick shallow or intermediate blocks of Qwen3-VL-4B.

\paragraph{Loss of the pruned model.}
Minitron~\cite{sreenivas2024minitron} compares candidate blocks by the language-modeling loss of the pruned model on calibration text, which is the LM-loss criterion of \cref{tab:main} once the loss is computed on the answers of the probe set.
SLEB~\cite{song2024sleb} removes blocks one layer at a time, re-scoring the perplexity of the pruned model after each removal, and Lu \etal~\cite{lu2024reassessing} find that removing the last layers is competitive with these criteria, which the deepest-block baseline of \cref{tab:main} represents.
A loss criterion reads the untrained pruned model and therefore sees the full damage $\varepsilon_i(q_i)$ of \cref{eq:supp-damage}, fluency and query use together.

\paragraph{Recoverability without training.}
ReplaceMe~\cite{shopkhoev2025replaceme} fits a closed-form linear map from the input to the output of the removed block and keeps the map in place of the block; LinearPatch (Chen \etal, NeurIPS 2025) patches the interface of the removed block with a similar linear transform; SPSR~\cite{yang2026spsr} scores each layer by how well such a map restores its output, which is the per-layer recovery ability averaged over a block in \cref{tab:supp-windows}; and Su \etal~\cite{su2026repair} show that the optimal set of layers changes once this repair is taken into account.
These criteria estimate how much of the representation a linear step can give back, and when their layer scores are averaged over a contiguous block they favor the deep blocks of Qwen3-VL-4B, like $\rho_q$ (\cref{sec:supp-windows}).
What they do not measure is whether the restored representation still carries the question.

\paragraph{Vision-language criteria.}
Short-LVLM~\cite{ma2025shortlvlm} computes the similarity on the 10\% of tokens with the strongest vision-language interaction and, by construction, selects layers from the deeper half of the decoder; Khaki \etal~\cite{khaki2026pruningregimes} choose layers by feature similarity separately on vision and language tokens.
Both select by representation, on the unpruned model, and Short-LVLM is undefined for the Gated DeltaNet layers of MiniCPM-V, which have no attention map (\cref{sec:supp-perlayer}).

\paragraph{Training the candidates.}
Minitron~\cite{muralidharan2024minitron}, DarwinLM~\cite{tang2025darwinlm}, and LOOP~\cite{xu2026loop} rank candidates after a short training run, and Feng \etal~\cite{feng2026oracle} show on tens of thousands of pruned networks that the ranking before retraining is a poor guide to the one after it.
This is the regime that \cref{tab:supp-sweep} reproduces on Qwen3-VL-4B, with seven candidates recovered under one recipe, and it is what $\rho_q$ predicts from forward passes: it reads the untrained pruned model like a loss criterion, but through the change of the loss under a change of the query rather than through the loss itself.

\section{Scores of every candidate block}
\label{sec:supp-windows}

\begin{table}[t]
  \centering
  \footnotesize
  \setlength{\tabcolsep}{3pt}
  \begin{tabular}{lcccccc}
    \toprule
    Block & $\rho_q$ $\uparrow$ & LM loss $\downarrow$ & $\Sigma$BI $\downarrow$ & Angle $\downarrow$ & SPSR $\uparrow$ & S-LVLM $\uparrow$ \\
    \midrule
    \rowcolor{panelbg} \multicolumn{7}{l}{\textit{Qwen3-VL-4B, $k = 8$}} \\
    3--10 & 0.301 & 7.43 & \textbf{0.283} & 0.322 & 0.582 & 0.934 \\
    4--11 & 0.186 & 6.26 & 0.333 & 0.297 & 0.512 & 0.932 \\
    5--12 & 0.241 & 4.78 & 0.370 & \textbf{0.241}$^{?}$ & 0.426 & 0.932 \\
    6--13 & 0.275 & 4.35 & 0.412 & 0.244 & 0.338 & 0.933 \\
    7--14 & 0.155 & 1.68 & 0.454 & 0.241$^{?}$ & 0.362 & 0.933 \\
    8--15 & 0.156 & 1.62 & 0.490 & 0.246 & 0.290 & 0.933 \\
    9--16 & 0.247 & 1.35 & 0.502 & 0.256 & 0.240 & 0.935 \\
    10--17 & 0.245 & 1.30 & 0.506 & 0.250 & 0.210 & 0.938 \\
    11--18 & 0.264 & 1.21 & 0.499 & 0.250 & 0.194 & 0.941 \\
    12--19 & 0.303 & \textbf{1.20}$^{?}$ & 0.492 & 0.253 & 0.199 & 0.943 \\
    13--20 & 0.345 & 1.21 & 0.467 & 0.251 & 0.221 & 0.947 \\
    14--21 & 0.393 & 1.20$^{?}$ & 0.451 & 0.244 & 0.242 & 0.949 \\
    15--22 & 0.304 & 1.24 & 0.437 & 0.241$^{?}$ & 0.256 & 0.950 \\
    16--23 & 0.215 & 1.36 & 0.432 & 0.257 & 0.262 & 0.951 \\
    17--24 & 0.320 & 1.67 & 0.435 & 0.269 & 0.285 & 0.950 \\
    18--25 & 0.433 & 1.71 & 0.417 & 0.273 & 0.327 & 0.952 \\
    19--26 & 0.414 & 1.83 & 0.402 & 0.287 & 0.360 & 0.953 \\
    20--27 & 0.305 & 2.16 & 0.387 & 0.289 & 0.389 & 0.955 \\
    21--28 & 0.348 & 2.24 & 0.393 & 0.296 & 0.420 & 0.955 \\
    22--29 & 0.450 & 2.60 & 0.397 & 0.291 & 0.454 & 0.955 \\
    23--30 & 0.447 & 3.71 & 0.399 & 0.298 & 0.491 & 0.957 \\
    24--31 & 0.666 & 3.52 & 0.392 & 0.300 & 0.548 & 0.959 \\
    \rowcolor{oursbg} 25--32 & \textbf{0.692} & 2.81 & 0.385 & 0.300 & 0.591 & \textbf{0.960} \\
    26--33 & 0.620 & 2.29 & 0.401 & 0.288 & \textbf{0.597} & 0.959 \\
    27--34 & 0.683 & 3.77 & 0.431 & 0.287 & 0.556 & 0.957 \\
    28--35 & 0.584 & 4.15 & 1.090 & 0.333 & 0.485 & 0.903 \\
    \midrule
    \rowcolor{panelbg} \multicolumn{7}{l}{\textit{MiniCPM-V-4.7-1B, $k = 4$}} \\
    4--7 & 0.158 & 1.76 & 0.446 & 0.351 & 0.238 & -- \\
    8--11 & 0.229 & \textbf{1.29} & \textbf{0.390} & \textbf{0.304} & 0.193 & -- \\
    12--15 & 0.163 & 2.63 & 0.431 & 0.346 & 0.322 & -- \\
    \rowcolor{oursbg} 16--19 & \textbf{0.473} & 2.50 & 0.395 & 0.340 & \textbf{0.371} & -- \\
    \bottomrule
  \end{tabular}
  \caption{\textbf{Angle, $\Sigma$BI and LM loss pick shallower blocks than $\rho_q$.} Zero-training scores of every candidate block; bold marks each criterion's pick; $^{?}$: tied at this precision, to be settled from the unrounded scores. S-LVLM (Short-LVLM) is undefined for the linear-attention layers of MiniCPM-V.}
  \label{tab:supp-windows}
\end{table}

\begin{table*}[t]
  \centering
  \footnotesize
  \setlength{\tabcolsep}{3pt}
  \begin{tabular}{lcccccccc}
    \toprule
    Block & $\rho_q$ & val NLL & MMB & DREAM & V-MME & MotionB. & Dup. (\%) & Ans. (\%) \\
    \midrule
    4--7 & 0.158 & \textbf{0.714} & 1.320 & 30.7 & 38.6 & 36.6 & 0.38 & 93.0 \\
    8--11 & 0.229 & 0.742 & 1.474 & 30.6 & 42.0 & 41.2 & 0.27 & 89.6 \\
    12--15 & 0.163 & 0.844 & 1.585 & 31.1 & 32.0 & 39.8 & 0.11 & 81.8 \\
    \rowcolor{oursbg} 16--19 & \textbf{0.473} & 0.749 & \textbf{1.703} & \textbf{32.2} & \textbf{53.6} & \textbf{50.4} & \textbf{0.08} & 96.6 \\
    \midrule
    original model & 1 & -- & 1.825 & 32.5 & 56.0 & 51.7 & 0.08 & 98.3 \\
    no removal, self-distilled & -- & -- & 1.856 & 32.3 & 55.4 & 51.2 & 0.11 & 98.1 \\
    \bottomrule
  \end{tabular}
  \caption{\textbf{The highest-$\rho_q$ block recovers best on every benchmark.} MiniCPM-V-4.7-1B, $k = 4$, final recipe; last rows: the original model, and the unpruned model after the same recovery. Dup.: near-duplicate answer pairs across questions on one video (\cref{sec:supp-behav}). Ans.: Video-MME answers with an extractable option.}
  \label{tab:supp-depth}
\end{table*}

\begin{table*}[t]
  \centering
  \footnotesize
  \setlength{\tabcolsep}{3pt}
  \begin{tabular}{lcccc}
    \toprule
    Targets & 4K, $r16$ & 8K, $r16$ & 16K, $r16$ & 16K, $r64$ \\
    \midrule
    Original model (self-distillation) & 1.738 / 33.5 & 1.775 / 33.8 & 1.770 / 34.0 & 1.746 / 33.4 \\
    Qwen3-VL-30B-A3B & 1.633 / 32.4 & 1.580 / 31.7 & 1.573 / 32.1 & 1.663 / 32.6 \\
    Qwen3-VL-32B & 1.750 / 33.8 & 1.751 / 34.0 & 1.769 / 34.1 & 1.801 / 34.6 \\
    \midrule
    \rowcolor{panelbg} \multicolumn{5}{l}{\textit{Other recovery variants (self-distillation, 4K, $r16$ unless noted)}} \\
    \multicolumn{3}{l}{+ token-level KL to $f$, $\alpha = 0.25 / 0.5 / 0.75$} & \multicolumn{2}{c}{1.716 / 1.732 / 1.691} \\
    \multicolumn{3}{l}{progressive removal, 2 layers per step, 4K / 16K} & \multicolumn{2}{c}{1.659 / 1.735} \\
    \multicolumn{3}{l}{no removal, annotations / self-distillation} & \multicolumn{2}{c}{1.165 / 1.962} \\
    \bottomrule
  \end{tabular}
  \caption{\textbf{A stronger teacher adds to self-distillation once data and rank grow.} Qwen3-VL-4B with block 25--32 removed; MMBench-Video / DREAM-1K F1, bottom rows MMBench-Video only. Larger sets are supersets of smaller ones.}
  \label{tab:supp-grid}
\end{table*}

\begin{table}[t]
  \centering
  \footnotesize
  \setlength{\tabcolsep}{2.6pt}
  \begin{tabular}{lccccc}
    \toprule
    Block & $\rho_q$ & MMB & DREAM & V-MME & MotionB. \\
    \midrule
    8--15 & 0.156 & 1.060 & 29.3 & 35.2 & 38.7 \\
    4--11 & 0.186 & 1.095 & 33.8 & 36.4 & 21.4 \\
    14--21 & 0.393 & 1.243 & 27.5 & -- & -- \\
    18--25 & 0.433 & 1.355 & 30.7 & 7.3$^{*}$ & 13.2$^{*}$ \\
    22--29 & 0.450 & 1.560 & 33.4 & 25.4 & 36.7 \\
    28--35 & 0.584 & 1.700 & 33.7 & 64.6 & 60.5 \\
    \rowcolor{oursbg} 25--32 & \textbf{0.692} & \textbf{1.801} & \textbf{34.6} & \textbf{64.6} & \textbf{60.8} \\
    \midrule
    \rowcolor{panelbg} \multicolumn{6}{l}{\textit{Spearman with the recovered score}} \\
    Criterion & & MMB & DREAM & V-MME & MotionB. \\
    \midrule
    $\rho_q$ & & \textbf{1.00} & \textbf{0.57} & \textbf{0.52} & 0.60 \\
    LM loss & & $-0.36$ & $-0.89$ & $-0.64$ & $-0.14$ \\
    Top-5 agreement & & $-0.32$ & $-0.85$ & $-0.54$ & $-0.06$ \\
    Angle & & $-0.68$ & $-0.89$ & $-0.81$ & $-0.54$ \\
    $\Sigma$BI & & 0.07 & \textbf{0.57} & 0.03 & $-0.20$ \\
    Depth & & 0.93 & 0.36 & 0.46 & \textbf{0.66} \\
    \bottomrule
  \end{tabular}
  \caption{\textbf{$\rho_q$ orders the seven recovered blocks exactly by MMBench-Video.} Blocks of Qwen3-VL-4B sorted by $\rho_q$; bottom: Spearman correlation of each criterion with the recovered score. $^{*}$Mostly answer-format failures.}
  \label{tab:supp-sweep}
\end{table}

\cref{tab:supp-windows} lists the zero-training scores of every candidate block under every criterion.
LM loss is the increase of the answer NLL on the probe set; $\Sigma$BI is Block Influence~\cite{men2024shortgpt} over all tokens, summed over the block; Angle is the last-token angular distance between the input and output of the block~\cite{gromov2024unreasonable,shopkhoev2025replaceme}; SPSR is the mean per-layer recovery ability~\cite{yang2026spsr}; and S-LVLM is the mean per-layer similarity on the top 10\% of vision-language tokens~\cite{ma2025shortlvlm}.
On Qwen3-VL-4B, the similarity and loss criteria select shallow or intermediate blocks (3--10, 5--12, 12--19), while $\rho_q$ rises toward the deep blocks and peaks at 25--32.
The two criteria that look beyond hidden-state similarity, the recovery ability of SPSR and the token-selective similarity of Short-LVLM, also favor deep blocks when they are averaged over a block (26--33 and 25--32).

\section{Seven recovered blocks of Qwen3-VL-4B}
\label{sec:supp-sweep}

\begin{figure*}[t]
  \centering
  \includegraphics[width=\textwidth]{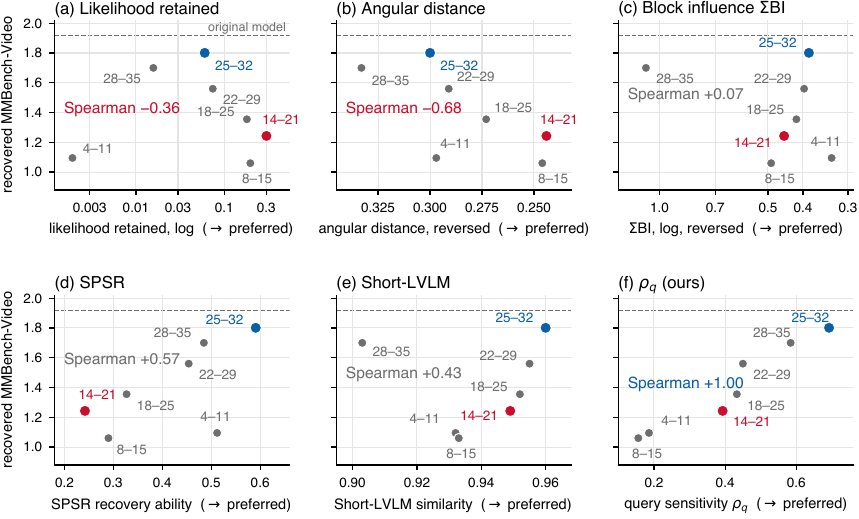}
  \caption{\textbf{Only $\rho_q$ orders the recovered blocks exactly.} The seven recovered blocks of Qwen3-VL-4B under six criteria; right is preferred by each criterion; red: 14--21, blue: 25--32; dashed: original model.}
  \label{fig:supp-scatter}
\end{figure*}

\cref{tab:supp-sweep} lists the seven blocks of Qwen3-VL-4B that we recover with the same recipe, distillation on Qwen3-VL-32B answers with 16K samples and rank 64, chosen to span the decoder from layer 4 to its end.
\cref{fig:supp-scatter} plots their MMBench-Video scores against every criterion of \cref{tab:supp-windows}.
Signs of the correlations are set so that a positive value means the criterion prefers the blocks that recover better.
$\rho_q$ orders them exactly as their MMBench-Video scores, a Spearman correlation of 1.0, and its correlation stays positive on every benchmark.
The pre-recovery scores point the other way: the LM loss, the top-5 agreement with the original model (the share of its answer tokens that the untrained pruned model ranks among its five most likely tokens), and the angular distance of the same blocks correlate negatively with the recovered score on all four benchmarks, and summed block influence is close to zero on three of them.
Correlations average ties and use the six blocks with multiple-choice scores on Video-MME and MotionBench.
The start layer of the block reaches 0.93 on MMBench-Video, below $\rho_q$, because the deeper block 28--35 recovers worse than 25--32.
The multiple-choice accuracy of 18--25 is dominated by answer-format failures: 70\% of its Video-MME responses contain no extractable option.
Five of the seven blocks were recovered on a second server with the identical recipe and data (eight GPUs with two samples each instead of four GPUs with gradient accumulation, the same effective batch of 16); the zero-training $\rho_q$ of every block is identical on both servers.

\section{Per-layer criteria}
\label{sec:supp-perlayer}

ShortGPT~\cite{men2024shortgpt}, SPSR~\cite{yang2026spsr}, and Short-LVLM~\cite{ma2025shortlvlm} score single layers and remove the $k$ best-scoring layers wherever they are.
On Qwen3-VL-4B, their own rules remove layers $\{3,4,5,6,7,25,26,27\}$, $\{3,4,5,7,30,31,32,33\}$, and $\{20,25,26,27,28,30,31,32\}$; on MiniCPM-V, ShortGPT removes $\{12,17,20,21\}$ and SPSR $\{3,4,20,21\}$, which splits the periods of linear and full attention, and Short-LVLM is undefined because the Gated DeltaNet layers have no attention map.
These sets lie outside the candidate set $\mathcal{C}_k$, so they are omitted from the contiguous-block comparison in \cref{tab:main} and carry no block-selection regret; each is recovered with the recipe of its panel, and its $\rho_q$ is computed on the same probe set as the blocks by removing the set in memory.
Short-LVLM selects its layers from the deeper half of the decoder by construction, and seven of its eight layers lie inside the block of \ours.
On MiniCPM-V, the set of ShortGPT recovers to 1.740 on MMBench-Video, level with the block of \ours ($+0.037$ [$-0.005$, $+0.078$]), and the set of SPSR to 1.625, $0.079$ [$0.033$, $0.123$] below it; both stay above the block 8--11 that the similarity and loss criteria select ($+0.27$ [$+0.22$, $+0.31$] and $+0.15$ [$+0.10$, $+0.20$]).

\section{All candidate blocks of MiniCPM-V}
\label{sec:supp-depth}

\cref{tab:supp-depth} recovers every candidate block of MiniCPM-V-4.7-1B at $k = 4$ with the final recipe.
The block with the highest $\rho_q$, 16--19, is the best block on every benchmark and matches the original model in how often it gives near-duplicate answers to different questions (0.08\%), so \ours has zero regret.
Validation NLL after recovery, measured on 500 held-out recovery samples, ranks the blocks almost in reverse: 4--7 has the lowest validation NLL and the lowest MMBench-Video score.
$\rho_q$ places 12--15 below 8--11 while its MMBench-Video score is higher, and its multiple-choice accuracy is the lowest of the four because 18\% of its Video-MME responses contain no extractable answer, against 1.7\% for the original model.
Over the four blocks, the Spearman correlation between $\rho_q$ and the recovered score is 0.8 on MMBench-Video and Video-MME, 1.0 on MotionBench, and 0.4 on DREAM-1K, whose fixed instruction makes it the benchmark least dependent on the query.

\section{Recovery grid}
\label{sec:supp-grid}

\cref{tab:supp-grid} reports every recovery configuration we trained on Qwen3-VL-4B with block 25--32 removed.
Self-distillation is within the resolution of the comparison of the 32B teacher at 4K and 16K with rank 16 ($-0.001$ [$-0.039$, $+0.037$] at 16K), and the 32B teacher pulls ahead only with rank 64 at 16K samples ($+0.055$ [$+0.014$, $+0.094$] on MMBench-Video, $+1.2$ [$+0.3$, $+2.1$] F1 on DREAM-1K), so a stronger teacher adds to self-distillation once data and adapter capacity grow, while the 30B-A3B teacher is below it in every column.
Adding a token-level Kullback--Leibler (KL) term~\cite{gu2024minillm} to self-distillation gives no further gain, and removing the block two layers at a time with recovery after each step does not improve over removing it at once, in line with Minitron~\cite{muralidharan2024minitron}.
The unpruned controls show that the annotations themselves pull a model toward description: fine-tuning the original model on them lowers it to 1.165 on MMBench-Video, while self-distillation leaves it at 1.962.

\section{Data composition}
\label{sec:supp-data}

\begin{table}[t]
  \centering
  \footnotesize
  \setlength{\tabcolsep}{2pt}
  \begin{tabular}{llccccc}
    \toprule
    Block & Recovery data & MMB & DREAM & Narr.\,\% & Dup.\,\% & Q-ov. \\
    \midrule
    \multicolumn{2}{l}{-- (original model)} & 1.917 & 35.0 & 10.6 & 0.27 & 0.65 \\
    \midrule
    14--21 & mixed, 16K & 1.243 & 27.5 & 36.5 & 0.65 & 0.48 \\
    14--21 & QA only, 8K & 1.290 & 26.8 & 15.3 & 0.49 & 0.52 \\
    14--21 & mixed, 8K & 1.177 & 27.1 & 39.0 & 1.44 & 0.46 \\
    \midrule
    25--32 & mixed, 16K & \textbf{1.801} & \textbf{34.6} & 18.8 & 0.23 & 0.64 \\
    25--32 & QA only, 8K & 1.796 & 33.5 & 9.2 & 0.11 & 0.64 \\
    25--32 & mixed, 8K & 1.773 & 33.8 & 22.4 & 0.19 & 0.63 \\
    \bottomrule
  \end{tabular}
  \caption{\textbf{Captions in the recovery data set the style, not the order.} Qwen3-VL-4B with block 14--21 or 25--32 removed, recovered by distillation on Qwen3-VL-32B answers (rank 64) from the mixed 16K set, from its 8K QA samples alone, or from an 8K mixed subset. Narr.: share of MMBench-Video answers that open by narrating the video; Dup.: share of query pairs about the same video with near-duplicate answers; Q-ov.: share of the query's content words reused in the answer (\cref{sec:supp-behav}).}
  \label{tab:supp-data}
\end{table}

\begin{table}[t]
  \centering
  \footnotesize
  \setlength{\tabcolsep}{2.5pt}
  \begin{tabular}{llcccc}
    \toprule
    Block & Recovery data & V-MME & MotionB. & Parsed\,\% & Top\,\% \\
    \midrule
    none & original model & 65.4 & 61.5 & 100 / 100 & 29 / 30 \\
    \midrule
    14--21 & mixed, 16K & 19.6 & 24.2 & 57 / 78 & 49 / 79 \\
    14--21 & mixed, 4K & 14.4 & 21.8 & 47 / 75 & 56 / 90 \\
    14--21 & with MC, 4K & 44.1 & 48.0 & 100 / 100 & 41 / 36 \\
    \midrule
    25--32 & mixed, 16K & \textbf{64.6} & \textbf{60.8} & 100 / 100 & 33 / 29 \\
    \bottomrule
  \end{tabular}
  \caption{\textbf{Multiple-choice samples restore the answer format of block 14--21, not its accuracy.} Qwen3-VL-4B recovered with the same recipe on mixed data (captions and open-ended QA) or on a 4K set with one third multiple-choice samples. Parsed: share of responses with an extractable option; Top: share of the most frequent option among them (Video-MME / MotionBench).}
  \label{tab:supp-mc}
\end{table}

Half of the recovery data are captions, and the recovered 14--21 model narrates, so \cref{tab:supp-data} separates the data from the block: both blocks are recovered a second time on the 7,989 QA samples of the mixed 16K set alone and a third time on an 8K mixed subset of the same set, with the same labels, rank, and schedule.
The captions set the style: at equal data size, the narration rate of 14--21 falls from 39.0\% to 15.3\% when they are removed, close to the original model, and its MMBench-Video score rises by $+0.11$ [$+0.07$, $+0.15$], whereas 25--32 does not change ($-0.02$ [$-0.06$, $+0.02$]).
They do not set the order: 25--32 is ahead of 14--21 by $+0.56$, $+0.51$ [$+0.45$, $+0.56$], and $+0.60$ [$+0.54$, $+0.65$] under the three data sets, and under every one of them 14--21 gives near-duplicate answers to different queries about the same video two to seven times as often as 25--32.
Data size matters little for the selected block, $+0.03$ [$-0.01$, $+0.07$] from 8K to 16K mixed samples, and more for 14--21, $+0.07$ [$+0.03$, $+0.10$].

The recovery data also contain no multiple-choice sample, and about half of the Video-MME responses of the recovered 14--21 model contain no extractable option.
\cref{tab:supp-mc} therefore recovers 14--21 on two 4K sets with the same recipe: a mixed subset, and a set of 1,333 captions, 1,333 open-ended QA samples, and 1,334 multiple-choice turns of LLaVA-Video-178K from distinct videos, with their original annotations as targets and the same filters as the rest of the recovery data.
With multiple-choice samples, every response contains an option and accuracy rises by 29.7 [27.6, 31.9] points on Video-MME and 26.2 [24.4, 28.1] on MotionBench, so the format failure comes from the data.
The accuracy gap does not: this model remains 20.5 [18.3, 22.7] and 12.8 [10.9, 14.6] points below 25--32, which is recovered without any multiple-choice sample.

\section{Training dynamics}
\label{sec:supp-curves}

\begin{figure*}[t]
  \centering
  \includegraphics[width=\textwidth]{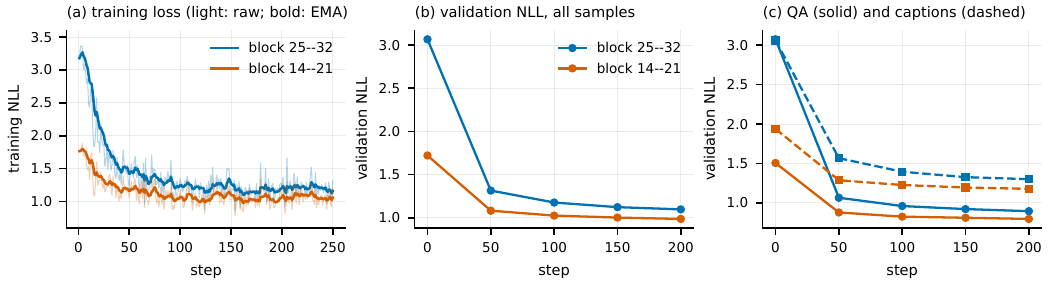}
  \caption{\textbf{The NLL gap between the blocks closes within 50 steps, and the block with the lower NLL recovers worse.} Qwen3-VL-4B with block 25--32 (blue) or 14--21 (orange) removed, fine-tuned on 4K annotations (\ding{172} in \cref{tab:recipe}); validation NLL every 50 steps on 200 held-out samples, split into QA and captions in (c).}
  \label{fig:supp-curves}
\end{figure*}

\cref{fig:supp-curves} shows the two recovery runs of the first row of \cref{tab:recipe}, blocks 25--32 and 14--21 of Qwen3-VL-4B fine-tuned on the same 4K annotations with rank 16 for 250 steps, which are the two runs for which we log every step.
Before training, the untrained 25--32 model has a validation NLL of 3.07 against 1.72 for 14--21, the fluency damage that the loss criteria read; after 50 steps the two are at 1.31 and 1.08, and after 200 steps at 1.10 and 0.99.
The block with the lower NLL throughout is 14--21, and it is the block that recovers to the lower score, 0.89 against 0.98 on MMBench-Video after these 250 steps (\cref{tab:recipe,sec:exp-predict}), which is the ordering that \cref{sec:supp-depth} also finds on MiniCPM-V.
Panel (c) splits the validation set: the QA samples sit below the captions for both blocks, and the gap between the blocks is similar on both kinds, so the NLL advantage of 14--21 is not a better fit to the questions in particular.

\section{Results by category}
\label{sec:supp-cat}

\begin{table}[t]
  \centering
  \footnotesize
  \setlength{\tabcolsep}{3pt}
  \resizebox{\linewidth}{!}{
  \begin{tabular}{lrccc}
    \toprule
    Category & $n$ & Qwen3-VL-4B & \ours & Qwen3-VL-2B \\
    \midrule
    \rowcolor{panelbg} \multicolumn{5}{l}{\textit{Video-MME, by duration}} \\
    Short (under 2 min) & 900 & 76.2 & 76.0 & 73.1 \\
    Medium (4--15 min) & 900 & 65.9 & 65.2 & 56.1 \\
    Long (30--60 min) & 900 & 54.1 & 52.7 & 48.6 \\
    \midrule
    \rowcolor{panelbg} \multicolumn{5}{l}{\textit{Video-MME, by task type}} \\
    Object Reasoning & 454 & 59.7 & 59.3 & 52.9 \\
    Object Recognition & 354 & 73.7 & 73.4 & 66.1 \\
    Information Synopsis & 323 & 77.4 & 76.5 & 76.5 \\
    Action Recognition & 313 & 66.1 & 68.1 & 59.4 \\
    Action Reasoning & 285 & 56.1 & 57.5 & 46.0 \\
    Counting Problem & 268 & 48.5 & 43.7 & 41.8 \\
    Attribute Perception & 222 & 77.9 & 75.7 & 75.2 \\
    Temporal Reasoning & 177 & 48.6 & 46.3 & 44.6 \\
    OCR Problems & 139 & 75.5 & 71.9 & 66.9 \\
    Spatial Reasoning & 56 & 76.8 & 83.9 & 75.0 \\
    Temporal Perception & 55 & 72.7 & 72.7 & 63.6 \\
    Spatial Perception & 54 & 74.1 & 70.4 & 63.0 \\
    \midrule
    \rowcolor{panelbg} \multicolumn{5}{l}{\textit{MotionBench, by category}} \\
    Motion Recognition & 1,478 & 66.2 & 67.0 & 60.1 \\
    Motion-related Objects & 690 & 78.6 & 79.3 & 77.5 \\
    Location-related Motion & 546 & 63.9 & 63.4 & 58.6 \\
    Action Order & 519 & 45.7 & 44.3 & 41.8 \\
    Repetition Count & 400 & 39.0 & 38.8 & 30.5 \\
    Camera Motion & 385 & 54.5 & 45.5 & 53.5 \\
    \bottomrule
  \end{tabular}}
  \caption{\textbf{The pruned 4B model stays ahead of the native 2B model in every duration group and in 16 of 18 categories.} Accuracy (\%) of the models of \cref{tab:final} on Video-MME and MotionBench by category; \ours is Qwen3-VL-4B with block 25--32 removed and recovered.}
  \label{tab:supp-cat}
\end{table}

\begin{table}[t]
  \centering
  \footnotesize
  \setlength{\tabcolsep}{2.6pt}
  \resizebox{\linewidth}{!}{
  \begin{tabular}{lr cccc ccc}
    \toprule
     &  & \multicolumn{4}{c}{Qwen3-VL} & \multicolumn{3}{c}{MiniCPM-V-4.7-1B} \\
    \cmidrule(lr){3-6} \cmidrule(lr){7-9}
    Ability group & $n$ & 4B & 25--32 & 14--21 & 2B & orig. & 16--19 & 8--11 \\
    \midrule
    Coarse perception & 303 & 2.22 & 2.09 & 1.62 & 1.95 & 2.07 & 1.93 & 1.81 \\
    Fine-grained, single & 959 & 1.98 & 1.90 & 1.35 & 1.81 & 1.90 & 1.81 & 1.53 \\
    Fine-grained, cross & 213 & 1.63 & 1.44 & 1.00 & 1.43 & 1.58 & 1.43 & 1.27 \\
    Hallucination & 62 & 1.15 & 1.34 & 0.20 & 1.13 & 1.17 & 0.77 & 0.60 \\
    Logic reasoning & 113 & 1.97 & 1.50 & 0.81 & 1.54 & 1.58 & 1.28 & 1.07 \\
    Attribute reasoning & 161 & 2.12 & 2.00 & 1.40 & 1.81 & 1.91 & 1.86 & 1.69 \\
    Relation reasoning & 132 & 1.77 & 1.63 & 0.98 & 1.50 & 1.93 & 1.81 & 1.48 \\
    Common sense & 81 & 2.01 & 1.59 & 1.08 & 1.71 & 1.65 & 1.54 & 1.20 \\
    Temporal reasoning & 242 & 1.60 & 1.50 & 1.00 & 1.41 & 1.47 & 1.37 & 1.13 \\
    \midrule
    All questions & 1,998 & 1.92 & 1.80 & 1.24 & 1.70 & 1.82 & 1.70 & 1.47 \\
    \bottomrule
  \end{tabular}}
  \caption{\textbf{The selected block keeps every ability group; the other block loses most on hallucination and logic.} MMBench-Video score (0--3) by ability group for the models of \cref{tab:main}; 25--32 and 16--19 are the blocks of \ours.}
  \label{tab:supp-cat-mmb}
\end{table}

\begin{table}[t]
  \centering
  \footnotesize
  \setlength{\tabcolsep}{3pt}
  \begin{tabular}{lr cc cc}
    \toprule
     &  & \multicolumn{2}{c}{Untrained} & \multicolumn{2}{c}{Recovered, 4K} \\
    \cmidrule(lr){3-4} \cmidrule(lr){5-6}
    Ability group & $n$ & 25--32 & 14--21 & 25--32 & 14--21 \\
    \midrule
    Coarse perception & 303 & 0.32 & 0.98 & 1.17 & 1.16 \\
    Fine-grained, single & 959 & 0.36 & 0.59 & 1.13 & 1.02 \\
    Fine-grained, cross & 213 & 0.26 & 0.53 & 0.75 & 0.85 \\
    Hallucination & 62 & 0.31 & 0.27 & 0.94 & 0.10 \\
    Logic reasoning & 113 & 0.19 & 0.24 & 0.70 & 0.57 \\
    Attribute reasoning & 161 & 0.26 & 0.72 & 1.00 & 0.80 \\
    Relation reasoning & 132 & 0.39 & 0.39 & 0.56 & 0.56 \\
    Common sense & 81 & 0.30 & 0.51 & 0.84 & 0.90 \\
    Temporal reasoning & 242 & 0.18 & 0.41 & 0.65 & 0.61 \\
    \midrule
    All questions & 1,998 & 0.31 & 0.59 & 0.98 & 0.89 \\
    \bottomrule
  \end{tabular}
  \caption{\textbf{Narration earns its credit on coarse perception.} MMBench-Video score by ability group for the untrained pruned Qwen3-VL-4B and for the same blocks after supervised fine-tuning on 4K annotations (\ding{172} in \cref{tab:recipe}).}
  \label{tab:supp-cat-untrained}
\end{table}

\cref{tab:supp-cat} breaks the multiple-choice accuracies of \cref{tab:final} down by the categories of the two benchmarks.
The pruned model stays within 1.4 points of the original model in every duration group of Video-MME and ahead of the 2B model in every one, by 2.9 points on short, 9.1 on medium, and 4.1 on long videos.
Over the 12 task types of Video-MME and the 6 categories of MotionBench, it is ahead of the 2B model in 16, level in one (information synopsis), and below in one (camera motion); against the original model, the losses concentrate in counting ($-4.8$), OCR ($-3.6$), and camera motion ($-9.0$), the one category in which the pruned model falls below the 2B model, while action recognition, action reasoning, and spatial reasoning are above the original.

\cref{tab:supp-cat-mmb} groups the MMBench-Video questions by the nine ability groups of the benchmark for the models of \cref{tab:main}.
The block selected by \ours stays within 0.13 of the original Qwen3-VL-4B on every perception group and on attribute reasoning, and is above the original on the hallucination questions, which ask whether something absent from the video is present (1.34 against 1.15); its largest losses are on logic reasoning, which is dominated by reading structured text and arithmetic ($-0.47$), and on common sense ($-0.42$).
The block of the similarity and loss criteria, 14--21, loses on every group, and most where the answer must contradict the video or the question: 0.20 on hallucination and 0.81 on logic reasoning, against 1.34 and 1.50 for 25--32.
The same pattern holds on MiniCPM-V, where 16--19 keeps the original score within 0.15 on every group except hallucination and logic, and 8--11 loses 0.37 or more on fine-grained perception, logic, and common sense.

\cref{tab:supp-cat-untrained} shows the same breakdown before recovery and after the 4K annotation recipe.
The untrained 14--21 model scores 0.98 on coarse perception (topic, emotion, scene, and style of the video), where a description of the video earns credit, against 0.59 on single-instance fine-grained perception and 0.24 on logic reasoning; this is the mechanism by which narration makes a query-blind model look lightly damaged before recovery (\cref{sec:exp-predict}).
After 250 steps, 25--32 is ahead of 14--21 on the hallucination questions (0.94 against 0.10) and on attribute and logic reasoning, while the two are level on coarse perception.

\section{Behavior metrics}
\label{sec:supp-behav}

All behavior metrics are computed on the MMBench-Video responses with fixed heuristics applied identically to every model.
Near-duplicate rate: for every pair of queries about the same video, the character-level similarity of the two answers (Python \texttt{SequenceMatcher} on the first 400 characters); the rate is the share of pairs with similarity at least 0.8.
Question overlap: the share of the query's content words (longer than three letters) that appear in the answer, averaged over questions.
Narration rate: the share of answers that open with a description of the video (\texttt{The video/clip/scene} followed by \texttt{begins}, \texttt{opens}, \texttt{starts}, \texttt{features}, \texttt{shows}, \texttt{depicts}, or \texttt{presents}, or \texttt{The video is a}).
Truncation rate: the share of answers that reach the 1,024-token limit.

\section{Qualitative examples}
\label{sec:supp-cases}

\begin{table*}[t]
  \centering
  \footnotesize
  \setlength{\tabcolsep}{4pt}
  \renewcommand{\arraystretch}{1.15}
  \begin{tabular}{@{}p{0.13\textwidth}p{0.405\textwidth}p{0.405\textwidth}@{}}
    \toprule
    & \textbf{Q1202} (Business \& Industrial). \emph{Did any human appear in this video?} Reference: \emph{No.}
    & \textbf{Q1512} (Finance). \emph{What's a debt, please tell me the exact definition introduced this video?} Reference: \emph{A debt is money you borrow from someone else that must be repaid.} \\
    \midrule
    Original & \textbf{3.0}, 120 chars. No, no human appears in the video. The entire process is automated, with robotic arms and machines performing all tasks.
    & \textbf{3.0}, 65 chars. A debt is money you borrow from someone else that must be repaid. \\
    \addlinespace
    25--32,\newline untrained & \textbf{3.0}, 5,262 chars, generation limit. No, no human appeared in the product Blue. The product Blue is a product of the factory, and the blue is a product of the world factory. [\ldots] The product has been Blue. The product has been Blue. The product has been Blue. [\ldots] The product has appeared in product. [the last sentence repeats 114 times]
    & \textbf{0.0}, 2,007 chars, generation limit. A Raymond is a small, **small, **small, **raying, **raye, **tating, **t1, **t1, **t1, **t1, [\ldots] **t\_t\_t\_t\_t\_t\_t\_t\_t\_t [\ldots] \\
    \addlinespace
    14--21,\newline untrained & \textbf{1.5}, 428 chars. The video shows a large industrial machine, likely used for tire manufacturing, with a black wheel being pressed onto a rotating platform. The machine is equipped with a hydraulic press and has a blue or green base. The camera pans around the machine as it operates, showing the production process of making tires. [\ldots]
    & \textbf{2.0}, 5,034 chars, generation limit. Let's break down what ``debt'' means in this context: A person who has borrowed money must pay it back. The cartoon shows a piggy bank with coins inside, and the girl is holding a calculator. This visual helps explain how to manage money wisely. The key takeaway is that you need to track your spending and save money. The cartoon shows a piggy bank with coins inside [\ldots] \\
    \addlinespace
    \rowcolor{oursbg} 25--32,\newline recovered & \textbf{3.0}, 34 chars. No, no human appears in the video.
    & \textbf{3.0}, 65 chars. A debt is money you borrow from someone else that must be repaid. \\
    \addlinespace
    14--21,\newline recovered & \textbf{0.0}, 917 chars. The video showcases a sophisticated industrial machine, likely used for manufacturing car parts or tires, with a focus on precision and automation. The machine features a large cylindrical component at the top, which is part of a complex assembly process involving multiple rollers and mechanical arms. [\ldots]
    & \textbf{0.0}, 1,881 chars. The video begins with a black screen displaying the text `Learn Bright' in red cursive font, followed by a white background featuring colorful confetti and a green background with dollar bills. The scene transitions to a close-up of a glass jar filled with coins on a wooden surface, with a hand placing a coin into it. [\ldots] \\
    \bottomrule
  \end{tabular}
  \caption{\textbf{Before recovery, block 25--32 breaks fluency and block 14--21 breaks query use; recovery repairs only the first.} Two MMBench-Video questions answered by Qwen3-VL-4B, by the untrained pruned models, and by the same models after supervised fine-tuning on 4K annotations (\ding{172} in \cref{tab:recipe}); bold: judge score (0--3).}
  \label{tab:supp-cases}
\end{table*}

\cref{tab:supp-cases} shows two MMBench-Video questions answered by the original Qwen3-VL-4B, by the two untrained pruned models, and by the same models after the 4K annotation recipe; \cref{fig:cases} in the main text shows the final models on further questions.
Before recovery, the two blocks fail in the two ways of \cref{sec:qure}.
The untrained 25--32 model starts an answer to the question and then loses fluency: it falls into a loop (one sentence repeats 114 times in the first example) or into fragments, and runs to the 1,024-token limit in both cases, as 96\% of its MMBench-Video answers do.
The untrained 14--21 model stays fluent and describes the video instead of answering it, which the judge still rewards with 1.5 and 2.0 points because the descriptions touch the asked-about content.
After 250 steps on the same data, 25--32 answers both questions in one sentence, exactly as the original model does, while 14--21 keeps narrating and scores 0 on both.

\section{On-device latency}
\label{sec:supp-edge}

The RK3588 columns of \cref{tab:final} are measured on a Rockchip RK3588 board.
Every model is converted to an 8-bit (w8a8) RKLLM model with toolkit 1.3.1, Qwen3-VL-2B being the official 1.2.3 conversion, and runs on the three-core NPU with runtime 1.3.1 at a fixed clock of 1\,GHz.
The input is one $448{\times}448$ image with a text query, 212 prompt tokens for Qwen3-VL and 84 for MiniCPM-V, so prefill times are not comparable with the 64-frame inputs of the A800 columns; Mem is the peak memory of the process.
Layer removal carries over to this board: prefill and decoding of Qwen3-VL-4B run 1.34$\times$ and 1.26$\times$ faster (2653 to 1979\,ms and 190.8 to 152.0\,ms per token) and its peak memory falls by 1.00\,GiB, or 18\%; MiniCPM-V-4.7-1B gains 1.22$\times$ and 1.31$\times$ (808 to 663\,ms and 45.1 to 34.4\,ms per token) and 0.30\,GiB, or 14\%.
Image encoding takes 2.3\,s for Qwen3-VL and 2.0\,s for MiniCPM-V and is unaffected by layer removal.

\begin{table}[t]
  \centering
  \small
  \begin{tabular}{@{}lc ccc@{}}
    \toprule
    Model & $L$ & Prefill & Decode & Mem \\
    \midrule
    Qwen3-VL-4B & 36 & 25953 & 258.9 & 5.68 \\
    \rowcolor{oursbg} \ours & 28 & 19049 & 208.0 & 4.68 \\
    Qwen3-VL-2B & 28 & 10164 & 121.1 & 3.21 \\
    \midrule
    MiniCPM-V-4.7-1B & 24 & 4805 & 46.3 & 2.21 \\
    \rowcolor{oursbg} \ours & 20 & 3932 & 35.4 & 1.92 \\
    \bottomrule
  \end{tabular}
  \caption{\textbf{On the board, the speedup holds for 8-frame video inputs.} RK3588 NPU, 8-bit RKLLM models, 8 uniformly sampled $448{\times}448$ frames, medians over 50 samples. Prefill (excluding frame encoding) and per-token decoding in ms; Mem: peak process memory of one inference in GiB.}
  \label{tab:supp-edge}
\end{table}

\cref{tab:supp-edge} repeats these measurements with video inputs of 8 uniformly sampled frames, each encoded as a $448{\times}448$ image and passed through the multi-image interface of RKLLM, on 50 samples of the latency set (25 from each open-ended benchmark, stratified as the full set), with greedy decoding of at most 128 new tokens and the cache cleared before every sample.
The prompts have 1,598 tokens for Qwen3-VL (196 visual tokens per frame) and 546 for MiniCPM-V (64 per frame); encoding the 8 frames takes 18.2\,s and 15.8\,s and is unaffected by layer removal.
The pruned Qwen3-VL-4B runs prefill 1.36$\times$ and decoding 1.24$\times$ faster than the original model (25,953 to 19,049\,ms and 258.9 to 208.0\,ms per token) and needs 1.00\,GiB less memory; the pruned MiniCPM-V gains 1.22$\times$ and 1.31$\times$ (4,805 to 3,932\,ms and 46.3 to 35.4\,ms per token) and 0.29\,GiB.
Mem is the peak resident memory of a fresh process over one inference.
The multi-image interface encodes every frame separately, whereas the video path of the A800 columns merges two frames into one temporal patch, so the prefill times of the two tables are not comparable.

\section{Depth budget on Qwen3-VL-4B}
\label{sec:supp-budget}

\begin{table}[t]
  \centering
  \footnotesize
  \setlength{\tabcolsep}{2.2pt}
  \begin{tabular}{lcccccc}
    \toprule
    $k$ & Block & $\rho_q$ & MMB & DREAM & V-MME & MotionB. \\
    \midrule
    8 & 25--32 & 0.692 & 1.801 & 34.6 & 64.6 & 60.8 \\
    10 & 25--34 & 0.813 & 1.643 & 34.2 & 64.6 & 60.8 \\
    12 & 23--34 & 0.615 & 1.225 & 31.1 & 25.1$^{*}$ & 29.8$^{*}$ \\
    \midrule
    \multicolumn{3}{l}{Qwen3-VL-2B (28 layers)} & 1.703 & 32.0 & 59.3 & 57.0 \\
    \bottomrule
  \end{tabular}
  \caption{\textbf{Eight layers is the budget that stays above the native 2B model on every benchmark.} Qwen3-VL-4B with the highest-$\rho_q$ block of each budget removed, recovered with the recipe of \cref{tab:supp-sweep}. $^{*}$One option receives 99.8\% and 86.8\% of the answers.}
  \label{tab:supp-budget}
\end{table}

\cref{tab:supp-budget} removes more than eight layers from Qwen3-VL-4B with the recipe of \cref{tab:supp-sweep}, each block being the one with the highest $\rho_q$ at its budget.
At $k = 10$ the recovered model reaches 1.64 on MMBench-Video, $0.16$ [$0.12$, $0.20$] below $k = 8$, while DREAM-1K and the two multiple-choice benchmarks are unchanged ($-0.3$ [$-1.3$, $+0.7$] F1, $-0.0$ [$-1.1$, $+1.1$] and $+0.0$ [$-0.9$, $+1.0$] points), and it keeps 77\% of the parameters against 82\%.
At $k = 12$ the best block keeps 0.62 of the query sensitivity and recovers to 1.23, below the natively trained Qwen3-VL-2B, and it gives one option to 99.8\% of the Video-MME and 86.8\% of the MotionBench questions.
On MiniCPM-V, the same sweep stops at $k = 8$: the block that block influence selects, 4--11, keeps 0.19 of the query sensitivity and recovers to 0.90 on MMBench-Video and 27.7 F1 on DREAM-1K under the same recipe, the case of \cref{sec:exp-budget}.

\section{Variation over seeds}
\label{sec:supp-seeds}

Every configuration of the paper is trained with seed 42, which fixes the LoRA initialization and the order of the training samples.
To measure the variation this hides, the 4K self-distillation of block 25--32 (\cref{tab:recipe}) is repeated with seeds 43 and 44 under an otherwise identical recipe.
The three runs score 1.738, 1.765, and 1.760 on MMBench-Video and 33.5, 33.6, and 33.7 F1 on DREAM-1K, a spread of 0.03 and 0.2 across seeds, and no pair of seeds differs by more than its paired interval ($+0.03$ [$-0.00$, $+0.06$] at most on MMBench-Video, $+0.2$ [$-0.7$, $+1.1$] at most on DREAM-1K).
The gaps that the paper rests on are an order of magnitude larger: $+0.56$ between the blocks 25--32 and 14--21 and $+0.23$ between 16--19 and 8--11 in \cref{tab:main}, and $+0.16$ between the budgets $k = 8$ and $k = 10$ in \cref{tab:supp-budget}.

\section{Limitations and future work}
\label{sec:supp-limits}

\paragraph{Limitations.}

\ours compares candidate blocks at a fixed depth budget; choosing the budget itself is left to the deployment constraint (\cref{sec:supp-budget} sweeps it on Qwen3-VL-4B), and the warning of \cref{sec:exp-budget} covers the case in which no candidate of a budget is recoverable.
Each configuration is trained with one seed, so the paired intervals capture the variation over questions and judge passes rather than over training runs; the three seeds of \cref{sec:supp-seeds} put that variation at 0.03 on MMBench-Video for one configuration, below every gap the paper reports as a difference.
On-device latency is measured on one board with single-image and 8-frame inputs; latency at 64 frames is measured on the server GPU only.

\paragraph{Future work.}
\ours scores one contiguous block at a time; the same two forward passes score any set of layers, so the search can be extended to non-contiguous sets or combined with a per-layer criterion that proposes the sets.
The pruned decoder keeps every token, and token compression~\cite{shen2025fastvid,shao2025holitom} keeps every layer, so the two savings compose on the same model; measuring the product of the two on the board is the next step toward the smallest video VLM that runs there.
Width pruning of the remaining layers~\cite{ashkboos2024slicegpt,sreenivas2024minitron} and the removal of vision-encoder blocks can be scored by the same query-ablation test, since $\rho_q$ reads only the answer likelihood under two queries and is agnostic to what was removed.
Finally, the probe set and the recovery data of this paper are videos with questions; image and document VLMs answer queries in the same way, so the same selection applies there with an image-caption instruction as the counterfactual.

{\small
\putbib[main]
}
\end{bibunit}

\end{document}